\documentclass[10pt,twocolumn,letterpaper]{article}

\usepackage[pagenumbers]{cvpr}

\usepackage[T1]{fontenc}
\usepackage{amsmath,amssymb}
\usepackage{booktabs,array,tabularx}
\usepackage{graphicx,xcolor}
\usepackage{capt-of}
\usepackage{colortbl}
\usepackage{multirow}
\usepackage{enumitem}
\usepackage{pifont}
\usepackage{tikz}
\usepackage{microtype}
\usepackage{algorithm}
\usepackage{algpseudocode}
\usepackage{stfloats}
\usepackage[most]{tcolorbox}
\newtcolorbox{promptbox}[1]{enhanced,colback=gray!4,colframe=black!72,coltitle=white,fonttitle=\bfseries\small,title={#1},boxrule=.5pt,arc=1.5pt,left=6pt,right=6pt,top=4pt,bottom=4pt,fontupper=\ttfamily\footnotesize,before upper={\raggedright\frenchspacing\setlength{\parindent}{0pt}\setlength{\parskip}{2pt}},before skip=0pt,after skip=0pt}
\newcommand{\ph}[1]{{\normalfont\bfseries$\langle$#1$\rangle$}}
\newcommand{\psec}[1]{\par\textbf{[#1]}\par\nopagebreak[4]}
\usetikzlibrary{arrows.meta,positioning,calc}
\definecolor{tablegroup}{gray}{0.94}
\definecolor{propgray}{gray}{0.55}
\newcommand{\gr}[1]{{\ifdefined\hypersetup\hypersetup{citecolor=propgray}\fi\color{propgray}#1}}
\usepackage{pgfplots}
\pgfplotsset{compat=1.17}
\definecolor{abOurs}{HTML}{4E8A7E}
\definecolor{abTanA}{HTML}{B4A487}
\definecolor{abTanB}{HTML}{D2C6AE}
\definecolor{abBluA}{HTML}{A3BEDD}
\definecolor{abBluB}{HTML}{7398C4}
\definecolor{abBluC}{HTML}{3F6A95}
\definecolor{abGain}{HTML}{C0392B}
\pgfplotsset{abbar/.style={
  width=\linewidth, height=4.0cm,
  ybar, bar width=0.62, bar shift=0pt,
  ymin=68, ymax=75.2, ytick={68,70,72,74},
  ylabel={VSI-Bench (\%)}, ylabel style={font=\scriptsize, yshift=-6pt},
  yticklabel style={font=\scriptsize, /pgf/number format/assume math mode=true},
  xticklabel style={font=\scriptsize, align=center, anchor=north, yshift=1pt},
  axis x line*=bottom, axis y line*=left, xtick style={draw=none},
  ymajorgrids, grid style={gray!18, line width=0.3pt},
  enlarge x limits=0.13, clip=false,
  nodes near coords, nodes near coords style={font=\scriptsize, color=black,
    fill=white, inner sep=0.6pt,
    /pgf/number format/fixed, /pgf/number format/fixed zerofill,
    /pgf/number format/precision=1, /pgf/number format/assume math mode=true},
  every node near coord/.append style={yshift=1.5pt},
}}
\newcommand{\abbase}{\draw[densely dashed, gray!70!black, line width=0.5pt] ({rel axis cs:0,0} |- {axis cs:0,70}) -- ({rel axis cs:1,0} |- {axis cs:0,70});}
\newcommand{\abbar}[3]{\addplot[draw=none,fill=#1] coordinates {(#2,#3)};}
\newcommand{\abours}[2]{\addplot[draw=none,fill=abOurs,nodes near coords style={font=\scriptsize\bfseries}] coordinates {(#1,#2)};}

\newcommand{\method}{Re3D}
\makeatletter
\renewcommand\paragraph{\@startsection{paragraph}{4}{\z@}{0.5em \@plus 0.25em \@minus 0.1em}{-1em}{\normalfont\normalsize\bfseries}}
\makeatother
\newcommand{\cmark}{\ding{51}}
\newcommand{\xmark}{\ding{55}}

\definecolor{cvprblue}{rgb}{0.21,0.49,0.74}
\usepackage[breaklinks,colorlinks,allcolors=cvprblue,hypertexnames=false]{hyperref}

\title{Re3D: Towards Agentic Spatial Reasoning via\\Recursive 3D-Guided Evolution from Videos\vspace{-10pt}}
\renewcommand{\thetitle}{Re3D: Towards Agentic Spatial Reasoning via\\Recursive 3D-Guided Evolution from Videos}

\author{
Junlin He$^{1,2,\dagger}$ \quad
Zikang Wang$^{4,\dagger}$ \quad
Delin Zhao$^{5,2,\dagger}$ \quad
Zhengrong Yue$^{4}$ \\[2pt]
Shaobin Zhuang$^{4}$ \quad
Xiaoyu Chen$^{3}$ \quad
Yali Wang$^{3,*}$ \\[5pt]
{\normalsize $^{1}$Southern University of Science and Technology \quad $^{2}$Shenzhen University of Advanced Technology} \\[1pt]
{\normalsize $^{3}$Shenzhen Institutes of Advanced Technology, Chinese Academy of Sciences} \\[1pt]
{\normalsize $^{4}$Shanghai Jiao Tong University \quad $^{5}$Nanjing University} \\[4pt]
{\small $^{\dagger}$Equal contribution. \qquad $^{*}$Corresponding author.}
}

\begin{document}
\twocolumn[{%
\renewcommand\twocolumn[1][]{#1}%
\maketitle
\vspace{-1.8em}
\begin{center}
    \centering
    \includegraphics[width=\textwidth]{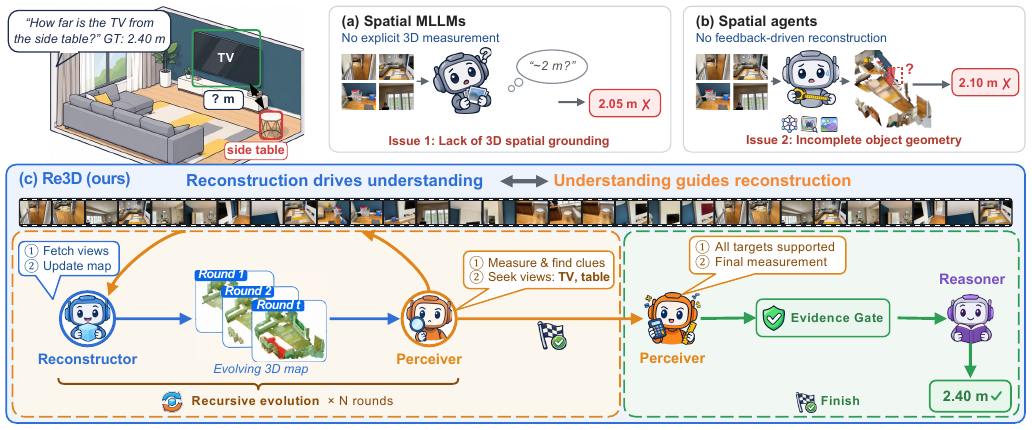}
    \vspace{-1.4em}
    \captionof{figure}{\textbf{Comparison of approaches to video spatial reasoning.}
    (a) Spatial MLLMs answer from sampled frames without explicit 3D measurement.
    (b) Spatial agents reconstruct from fixed frames, leaving target geometry incomplete.
    (c) In \method{}, reconstruction and understanding evolve recursively: the Perceiver identifies
    which clues the 3D map is missing, and the Reconstructor fetches missing views until target geometry is supported by enough views.}
    \label{fig:re3d_comparison}
\end{center}%
\vspace{-0.4em}
}]
\begin{abstract}
Spatial reasoning is an important problem for world modeling and embodied AI.
Despite recent progress,
most existing approaches operate on a fixed set of sampled frames,
lacking in-depth exploration of the relevant 3D space in videos for reliable reasoning.
To alleviate this problem,
we introduce \method{},
a training-free agent system for spatial reasoning via \textbf{Re}cursive \textbf{3D}-guided evolution,
which alternates between measuring on a 3D map and updating this map with newly selected frames.
Specifically,
\method{} comprises three core agents.
First,
a Perceiver agent leverages tools to parse clues from the current frames
and measures the current 3D map to identify missing clues.
Second,
a Reconstructor agent explores new frames relevant to the missing clues
and uses them to update the 3D map with complementary evidence.
The two agents repeat this cycle to refine the map from coarse to fine.
Finally,
a Reasoner agent receives the clues verified by an Evidence Gate to achieve robust spatial reasoning.
Without any training,
\method{} achieves state-of-the-art results on four spatial reasoning benchmarks, surpassing spatial MLLMs, agents, and even several closed-source models.
For example,
\method{} reaches 73.9 on VSI-Bench,
surpassing Cambrian-S (67.5) and GPT-5.4 (55.5).
It also reaches 46.3 on STI-Bench, 45.9 on UCS-Bench, and 49.1 on OVO-S-Bench,
the best among open-weight approaches.
Code is available at \url{https://github.com/Hefeng13/RE3D}.
\end{abstract}

\section{Introduction}
\label{sec:introduction}

Video spatial reasoning asks a model to infer the metric and relational properties of a 3D scene, such as object sizes, distances, directions, and routes, from a video that observes the scene one view at a time~\citep{yang2025vsi,lin2025mmsivideo}.
This ability underlies systems that must describe or act in physical space, from embodied agents exploring indoor scenes to assistants that answer questions over egocentric streams~\citep{yang2024threedmem,wang2026ucs,li2026ovos}.
A single view may provide too little geometric evidence to answer a question such as ``How far is the TV from the side table?'' (Fig.~\ref{fig:re3d_comparison}).
A reliable answer often requires integrating observations across viewpoints.
Answer quality therefore depends not only on how a model reasons, but also on whether it has observed the 3D geometry that the question requires.

\begin{figure*}[t]
\centering
\includegraphics[width=\textwidth]{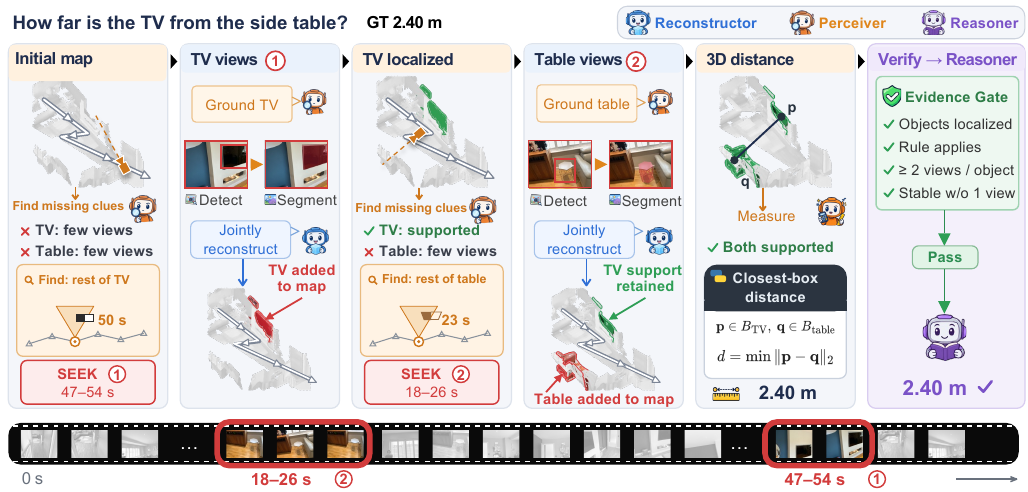}
\caption{\textbf{Reconstruction and understanding evolve recursively in \method{}.} The baseline frames observe the TV and side table in too few views. In each round, an already-reconstructed camera viewing the target anchors a nearby video search window (\ding{172}, \ding{173}), and the newly read frames are jointly reconstructed into the map. Once both objects are supported by enough views, the measured distance (2.40\,m) passes the Evidence Gate to the Reasoner. Red: newly added geometry; green: supported geometry.}
\label{fig:motivation}
\end{figure*}

Existing methods follow two main lines (Fig.~\ref{fig:re3d_comparison}a,b).
Spatial multimodal large language models (MLLMs) answer directly from uniformly sampled frames and strengthen the backbone with 3D geometry encoders, large-scale spatial data, reinforcement learning, or question-guided geometric memories~\citep{wu2025spatialmllm,zheng2025vgllm,ouyang2025spacer,cai2025sensenovasi,yang2025cambrians,lou2026spatialaxiom,gao2026qgeomem}.
However, they infer distances and sizes implicitly from visual tokens: even with 3D geometry encoders, the 3D cues remain internal features rather than an explicit map on which a distance or size can be measured and checked (Fig.~\ref{fig:re3d_comparison}a).
Spatial agents instead reconstruct the scene with 3D tools and measure on it~\citep{chen2025gca,dai2026sagent,he2026reasmory,wan2025eaglevision}.
However, they reconstruct from a fixed set of frames or offline over the whole video~\citep{dai2026sagent,wan2025eaglevision}, so when those frames see a target object in too few views, its geometry stays incomplete and the agent can still report a measurement from this incomplete geometry (Fig.~\ref{fig:re3d_comparison}b).

Our key insight is that 3D reconstruction and spatial understanding can drive each other in a closed loop (Fig.~\ref{fig:motivation}).
Reconstruction tells understanding which clues a measurement still misses (\eg, an object seen in only one view), and understanding in turn tells reconstruction where in the video to look next.
Specifically, although frames the agent has not yet examined (\emph{unread} frames) have no known camera poses, video continuity means that frames recorded close in time capture nearby views. An already-reconstructed camera facing the target can therefore anchor a search window over adjacent unread timestamps.
In Fig.~\ref{fig:motivation}, reconstructed cameras viewing the TV (at $50$\,s) and the side table (at $23$\,s), each seen in too few views, point to two short windows (\ding{172}, \ding{173}) whose unread frames complete both objects in 3D before their $2.40$\,m distance is measured.
This loop is iterative: each round builds on the map produced by the previous round.
We call it \emph{recursive 3D-guided evolution}; it runs within a single question and needs no training.

We introduce \method{}, a training-free agent coupling a frozen vision-language model with geometric tools (Fig.~\ref{fig:overview}).
In each round, a Reconstructor builds a 3D map from the frames read so far, and a Perceiver measures on this map to identify missing clues; the Reconstructor then locates the views that supply these clues and jointly reconstructs them into the map.
Because rough 3D estimates can guide the search yet mislead the final answer, an Evidence Gate passes only verified measurements to a Reasoner to answer alongside the baseline frames.

Our main contributions are as follows.
\begin{itemize}[leftmargin=*]
    \item We propose \method{}, a training-free agentic framework in which 3D reconstruction and spatial understanding drive each other through recursive 3D-guided evolution. The 3D map reveals which clues a measurement still misses, and the newly acquired views in turn refine the map for the next round.
    \item To gather missing views without knowing the camera poses of unread frames, we anchor video search windows around already-reconstructed cameras facing the target's 3D region. We further introduce an Evidence Gate with checks tailored to each question type, so that rough estimates guide search while only verified measurements reach the Reasoner.
    \item Without any training, \method{} improves two VLM backbones and achieves the best open-weight results across four benchmarks (VSI-Bench, STI-Bench, UCS-Bench, and OVO-S-Bench), outperforming both general and spatial MLLMs and even surpassing several closed-source models, such as GPT-5.4 on VSI-Bench.
\end{itemize}

\section{Related Work}
\label{sec:related}

\paragraph{Spatial reasoning in video MLLMs.}
Recovering metric distances, sizes, and directions from video remains a central weakness of multimodal large language models (MLLMs)~\citep{yang2025vsi,lin2025mmsivideo,wang2026ucs,li2026ovos}, including strong proprietary and open models~\citep{hurst2024gpt4o,gemini2024gemini15,bai2025qwen3vl,wang2025internvl35,zhang2024llavavideo}.
Spatial MLLMs address this weakness by training end to end~\citep{wu2025spatialmllm,zheng2025vgllm,ouyang2025spacer,wu2025vilasr,cai2025sensenovasi,yang2025cambrians,zhao2025spacemind,li2026geothinker,lou2026spatialaxiom,wu2026spatiolm}, either by injecting features from a 3D geometry encoder~\citep{wu2025spatialmllm,zheng2025vgllm}, by scaling spatial data and reinforcement learning~\citep{ouyang2025spacer,cai2025sensenovasi}, or by reasoning over an explicit metric cognitive map or a question-guided geometric memory~\citep{gao2026map2thought,gao2026qgeomem}.
However, their 3D understanding remains implicit: no explicit reconstruction exposes what a particular estimate still lacks, or lets it be measured and checked.

\paragraph{Reconstruction for spatial understanding.}
Training-free agents let 3D reconstruction drive understanding by offloading geometry to external tools~\citep{chen2025gca,dai2026sagent,cho2026spatialclaw,mou2026visra,he2026reasmory,chen2026vantage}.
GCA constrains tool computation with a formal reference frame and objective~\citep{chen2025gca}; Reasmory executes validated programs over a reconstructed 3D memory~\citep{he2026reasmory}; Think3D explores a reconstructed scene through camera operations and view switching~\citep{zhang2026think3d}; Skill-3D evolves scene-aware skills that guide tool use~\citep{li2026skill3d}; and ReTAC allocates additional agentic computation at test time on top of direct answering~\citep{wu2026retac}.
In these systems, information flows in one direction from fixed or offline reconstructions to reasoning, without feedback to acquire missing views and update the 3D map.

\paragraph{Understanding-driven evidence acquisition.}
The reverse direction lets understanding decide what to observe.
Agents for long videos iteratively decide which segments to inspect~\citep{wang2024videoagent,wang2025avp}, and recent spatial agents acquire evidence with 3D representations and frame selection~\citep{dai2026sagent,guan2026spaceera,wan2025eaglevision}: EagleVision reconstructs the whole video offline and retrieves the real frame nearest to a predicted bird's-eye-view pose~\citep{wan2025eaglevision}, and S-Agent lets the VLM plan which evidence is needed while tools lift objects into 3D~\citep{dai2026sagent}.
Next-best-view planning and embodied exploration likewise select views that reduce geometric uncertainty~\citep{rosman2018task,border2024see,zhu2026bayesiannbv,yang2024threedmem,zhao2026cov}.
However, semantic similarity alone often retrieves redundant angles, and in recorded videos the camera poses of unread frames are unknown beforehand.
\method{} closes the loop in both directions: missing clues found on the 3D map locate nearby unread segments via reconstructed cameras, and the newly fetched views are jointly reconstructed to guide the next round.

\section{\method{}}
\label{sec:method}

\begin{figure*}[t]
\centering
\includegraphics[width=\textwidth]{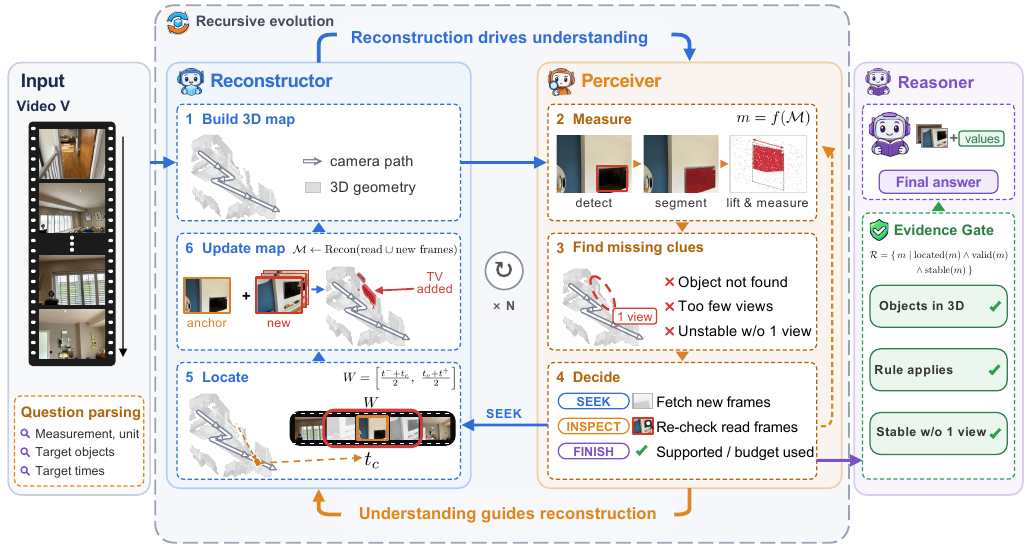}
\caption{\textbf{Overview of \method{}.} The Reconstructor builds a 3D map, and the Perceiver measures on it, identifies missing clues, and chooses \textsc{Seek}, \textsc{Inspect}, or \textsc{Finish}. On \textsc{Seek}, a reconstructed camera viewing the target's 3D region anchors a nearby video window $W$, and the newly read frames are jointly reconstructed into the map. After \textsc{Finish}, the Evidence Gate passes only verified measurements to the Reasoner.}
\label{fig:overview}
\end{figure*}

\method{} answers a spatial question about a video by letting 3D reconstruction and spatial understanding drive each other (Fig.~\ref{fig:overview}).
Given a video $V$ and a question $q$, the agent may access the full video in offline evaluation, or only the frames before the query time in streaming evaluation.
It starts from the uniformly sampled \emph{baseline frames} $\mathcal{U}$ from which a standard model would answer.
We call a frame \emph{read} once the agent has loaded and examined it, and \emph{unread} otherwise; unread frames have no known camera pose.
Three agents cooperate.
The \textbf{Perceiver} measures on a 3D map $\mathcal{M}$ of the read frames, identifies missing clues, and decides whether to read new frames, re-check read frames, or stop (Sec.~\ref{sec:init}).
The \textbf{Reconstructor} builds this map and updates it with newly selected frames (Sec.~\ref{sec:windows}).
Reconstruction tells the Perceiver which clues are missing, and the Perceiver tells the Reconstructor where to look; this mutual reinforcement is what we call recursive 3D-guided evolution.
The loop runs for at most five \textsc{Seek} rounds ($\times N$ in Fig.~\ref{fig:overview}).
We call reading new frames \emph{frame acquisition}.
Once acquisition stops, an \textbf{Evidence Gate} passes only verified measurements to the \textbf{Reasoner}, which produces the final answer (Sec.~\ref{sec:filter}).
A single frozen VLM serves both the Perceiver and the Reasoner, whereas reconstruction, measurement, checks, and window search are run by fixed programs and vision tools (Appendix~\ref{app:tools}).

\subsection{Perceiver: Finding Missing Clues on the Map}
\label{sec:init}

\paragraph{Parsing the question.}
Before looking at any frame, the Perceiver parses the question into what to measure, its unit, the objects involved, and any times the question names.
For relative direction, for example, it records which object the observer stands at, which object the observer faces, and which object is asked about.
Parsing the question first keeps the agent from drifting toward whichever objects happen to appear in the baseline frames.
Once the Reconstructor builds a map (Sec.~\ref{sec:windows}), the Perceiver checks image crops to confirm which 3D object is the one named in the question, leaving uncertain matches unresolved.

\paragraph{Measuring on the map.}
The Perceiver computes the required measurement $m=f(\mathcal{M})$ from the current map (step~2 in Fig.~\ref{fig:overview}), where $f$ is a simple geometric rule chosen by question type (Appendix~\ref{app:operators}).
For example, absolute distance is the shortest distance between two gravity-aligned 3D boxes.

\paragraph{Finding missing clues.}
Before trusting a measurement, the Perceiver checks which clues are still missing (step~3).
It looks for four kinds: (i)~an object in the question that has not been found; (ii)~an object found in 2D but not yet placed in 3D; (iii)~an object matched inconsistently across views; and (iv)~an object seen in too few or unstable views.
To detect case~(iv), we remove one view of object $o$ at a time, rebuild $o$ from the remaining views, and record how much the measurement changes:
\begin{equation}
\sigma_o=\max_{i\in\mathcal{V}_o}\bigl|\,f(\mathcal{M})-f(\mathcal{M}_{-i})\,\bigr|,
\label{eq:sensitivity}
\end{equation}
where $\mathcal{V}_o$ is the set of views from which $o$ is currently reconstructed and $\mathcal{M}_{-i}$ is the map with view $i$ of $o$ removed; for directions, the change is measured as an angle.
A large $\sigma_o$ means that the value hinges on a single view, so $o$ needs views from other angles.
In practice, $o$ is flagged when removing one view changes a distance by more than the larger of 10\% and 5\,cm, or a direction by more than $15^\circ$ (Appendix~\ref{app:diagnosis}).

\paragraph{Deciding the next step.}
\label{sec:perceiver}
Each kind of missing clue suggests its own fix (step~4): case~(i) calls for searching read or unread frames, cases~(ii) and~(iii) call for re-checking read frames, and case~(iv) calls for new views from the Reconstructor.
Given a structured prompt with the question, current measurements, missing clues, possible actions, remaining budget, and a bird's-eye view of the map, the Perceiver chooses \textsc{Seek} to have the Reconstructor read new frames, \textsc{Inspect} to re-check read frames, or \textsc{Finish} to stop.
\textsc{Inspect} handles clues that need no new video: an object may already appear in a read frame that was never searched for it, or the masks of two objects may have been merged.
It reruns detection on read frames, re-checks conflicting masks, or adds 2D views of an object to the reconstruction, after which the map is updated as in Sec.~\ref{sec:update}.
After each \textsc{Seek} or \textsc{Inspect}, the Perceiver measures and checks the updated map again, closing the loop.

\subsection{Reconstructor: Updating the 3D Map}
\label{sec:windows}

\paragraph{Initial map.}
The Reconstructor first builds a 3D map from the baseline frames (step~1).
Among them, the Perceiver and SigLIP~\citep{zhai2023siglip}, an image--text matching model, select up to 16 frames that most likely show the objects in the question, and the map is reconstructed from this subset.
Speed3R~\citep{ren2026speed3r} predicts camera poses and 3D points in a shared coordinate frame, Depth Anything 3~\citep{da32025} recovers metric scale, and GeoCalib~\citep{veicht2024geocalib} estimates the gravity direction.
Rex-Omni~\citep{jiang2025rexomni} detects and SAM~3~\citep{carion2025sam3} segments the objects in the question; their masks are turned into 3D points, and the same object is matched across views (Appendix~\ref{app:admission}).
The map $\mathcal{M}$ thus stores the read frames, their cameras and depth maps, and the 3D boxes of the objects in the question.
Each 3D object also records the frames it was built from, which the later checks rely on.

\paragraph{Locating new views in unread frames.}
When the Perceiver reports that an object $o$ is seen in too few views or measured unstably (Sec.~\ref{sec:init}), the Reconstructor must find unread frames that show $o$ from new angles, even though these frames have no camera poses yet (step~5).
Our key observation is that a video is captured continuously: unread frames recorded shortly before or after a reconstructed camera view the scene from nearby viewpoints.
The Reconstructor therefore projects the rough 3D location of $o$ into all reconstructed cameras---including those where $o$ was not initially detected or admitted---to find cameras that look toward $o$, and prefers those viewing $o$ from a direction not yet covered:
\begin{equation}
s(c)=\min_{j\in\mathcal{V}_o}\bigl(1-\mathbf{v}_c^{\top}\mathbf{v}_j\bigr),
\label{eq:novelty}
\end{equation}
where $\mathbf{v}_c$ and $\mathbf{v}_j$ are unit directions from $o$ toward camera $c$ and toward the camera of view $j\in\mathcal{V}_o$ (Eq.~(\ref{eq:sensitivity})).
Since $1-\mathbf{v}_c^{\top}\mathbf{v}_j$ is 0 when the two directions coincide and grows as the angle between them widens, the score is zero for a camera that already contributes to $o$ and grows as $c$ sees $o$ from a more different angle (full ranking in Appendix~\ref{app:diagnosis}).
If no other camera sees $o$, \eg, when $o$ appears in a single view, that view itself is selected.

The selected camera, recorded at time $t_c$, then serves as a temporal anchor.
Let $t^{-}$ and $t^{+}$ be the times of the reconstructed cameras just before and after it; the search window is
\begin{equation}
W=\Bigl[\tfrac{t^{-}+t_c}{2},\ \tfrac{t_c+t^{+}}{2}\Bigr],
\label{eq:window}
\end{equation}
\ie, the part of the video that is closer in time to $c$ than to any other reconstructed camera, clipped to the accessible range.
For example, in Fig.~\ref{fig:motivation}, the camera at 50\,s that views the TV anchors the window 47--54\,s.
The Reconstructor reads only unread frames inside $W$, which likely show $o$ from nearby, unseen angles without requiring their poses in advance (Fig.~\ref{fig:motivation} shows two such rounds).
If $o$ has not yet been located in 3D, search samples the largest unread video intervals.
For appearance order, once an object is mapped, projecting it into reconstructed cameras \emph{preceding} its earliest detection anchors earlier windows where it may already appear; room-size and camera-motion queries likewise place windows at unread sweep or trajectory gaps (Appendix~\ref{app:diagnosis}).

\paragraph{Updating the map.}
\label{sec:update}
From the frames read in $W$ (step~6), SigLIP keeps those most relevant to the objects in the question and removes near-duplicates.
Rex-Omni and SAM~3 segment candidate objects in the kept frames for the Perceiver to verify and bind; frames containing them are jointly reconstructed with existing views by rerunning reconstruction and cross-view matching instead of appending points to fixed poses.
The updated map is then returned to the Perceiver for the next round.

\begin{table*}[!t]
\centering\small
\caption{\textbf{Comparison on VSI-Bench (\%).} Numerical answers are scored by mean relative accuracy (MRA) and multiple-choice answers by accuracy; Avg.\ is the mean over the eight tasks. \textbf{Bold} marks the best Avg.\ score among open-weight models. Proprietary models are shown in gray for reference. Subscripts denote the backbone VLM.}
\label{tab:main}
\setlength{\tabcolsep}{1.3pt}
\begin{tabular*}{\textwidth}{@{\extracolsep{\fill}}l*{9}{c}@{}}
\toprule
\multirow{2}{*}{Method} & \multicolumn{4}{c}{Numerical Answer (MRA)} & \multicolumn{4}{c}{Multiple-Choice Answer (Acc.)} & \multirow{2}{*}{Avg.}\\
\cmidrule(lr){2-5}\cmidrule(lr){6-9}
& Obj.\ Count & Abs.\ Dist. & Obj.\ Size & Room Size & Rel.\ Dist. & Rel.\ Dir. & Route Plan & Appr.\ Order & \\
\midrule
\rowcolor{tablegroup}\multicolumn{10}{@{}l}{\textbf{\textit{Proprietary Models}}}\\
\gr{GPT-4o~\cite{hurst2024gpt4o}} & \gr{46.2} & \gr{5.3} & \gr{43.8} & \gr{38.2} & \gr{37.0} & \gr{41.3} & \gr{31.5} & \gr{28.5} & \gr{34.0} \\
\gr{GPT-5~\cite{openai2025gpt5card}} & \gr{53.3} & \gr{34.5} & \gr{73.3} & \gr{47.5} & \gr{63.7} & \gr{48.7} & \gr{50.3} & \gr{68.9} & \gr{55.0} \\
\gr{GPT-5.4~\cite{openai2026gpt54}} & \gr{55.8} & \gr{43.6} & \gr{67.3} & \gr{55.7} & \gr{48.4} & \gr{50.5} & \gr{49.1} & \gr{73.2} & \gr{55.5} \\
\gr{Gemini-2.5-Pro~\cite{comanici2025gemini25}} & \gr{46.0} & \gr{37.4} & \gr{68.7} & \gr{54.4} & \gr{62.0} & \gr{43.9} & \gr{47.4} & \gr{68.8} & \gr{53.6} \\
\midrule
\rowcolor{tablegroup}\multicolumn{10}{@{}l}{\textbf{\textit{Open-weight General Models}}}\\
Qwen2.5-VL-7B~\cite{bai2025qwen25vl} & 25.2 & 10.5 & 36.4 & 29.6 & 38.4 & 38.0 & 29.8 & 26.8 & 29.3\\
InternVL3-8B~\cite{zhu2025internvl3} & 68.1 & 39.0 & 48.4 & 33.6 & 48.3 & 36.4 & 27.3 & 35.4 & 42.1\\
InternVL3.5-8B~\cite{wang2025internvl35} & - & - & - & - & - & - & - & - & 56.3\\
Qwen3-VL-8B~\cite{bai2025qwen3vl} & 65.8 & 48.1 & 74.6 & 58.5 & 58.0 & 52.0 & 33.5 & 62.4 & 56.6\\
\midrule
\rowcolor{tablegroup}\multicolumn{10}{@{}l}{\textbf{\textit{Open-weight Spatial Models}}}\\
SenseNova-SI\textsubscript{InternVL3-8B}~\cite{cai2025sensenovasi} & - & - & - & - & - & - & - & - & 68.8\\
SpatioLM\textsubscript{SenseNova-SI-8B}~\cite{wu2026spatiolm} & 81.9 & 55.7 & 75.2 & 71.5 & 78.2 & 74.4 & 47.9 & 87.8 & 71.6\\
Cambrian-S~\cite{yang2025cambrians} & 73.2 & 50.5 & 74.9 & 72.2 & 71.1 & 76.2 & 41.8 & 80.1 & 67.5\\
SpaceMind~\cite{zhao2025spacemind} & 73.3 & 61.4 & 77.3 & 74.2 & 67.2 & 88.4 & 44.3 & 70.6 & 69.6\\
SpatialAxiom~\cite{lou2026spatialaxiom} & 74.2 & 58.6 & 76.1 & 72.7 & 69.0 & 87.4 & 45.3 & 76.2 & 70.0\\
Q-GeoMem~\cite{gao2026qgeomem} & 74.8 & 59.9 & 76.5 & 75.3 & 71.1 & 87.2 & 50.0 & 74.6 & 71.2\\
OneCanvas~\cite{baranowski2026onecanvas} & 68.9 & 62.3 & 75.1 & 76.8 & 73.1 & 88.0 & 60.8 & 65.7 & 71.3\\
GeoThinker\textsubscript{Qwen3-VL-8B}~\cite{li2026geothinker} & - & - & - & - & - & - & - & - & 72.6\\
\midrule
\rowcolor{tablegroup}\multicolumn{10}{@{}l}{\textbf{\textit{Spatial Reasoning Agents}}}\\
ViSRA\textsubscript{InternVL3-8B}~\cite{mou2026visra} & 36.6 & 34.6 & 58.8 & 52.7 & 47.3 & 62.4 & 46.9 & 59.7 & 49.9\\
Think3D\textsubscript{Qwen3-VL-8B}~\cite{zhang2026think3d} & 48.3 & 38.5 & 51.2 & 58.1 & 41.6 & 52.9 & 45.4 & 60.8 & 49.6\\
Skill-3D\textsubscript{Qwen3-VL-8B}~\cite{li2026skill3d} & 56.5 & 48.6 & 59.8 & 67.9 & 52.0 & 60.1 & 58.4 & 66.8 & 58.8\\
GraFT\textsubscript{InternVL2-8B}~\cite{du2026graft} & 46.9 & 44.1 & 63.8 & 83.4 & 45.1 & 46.4 & 31.4 & 49.8 & 51.4\\
\midrule
\rowcolor{tablegroup}\multicolumn{10}{@{}l}{\textbf{\textit{Ours}}}\\
\method{}\textsubscript{Qwen3-VL-8B} & 66.9 & 58.6 & 73.7 & 72.1 & 60.5 & 68.4 & 38.7 & 71.8 & 63.8\\
\method{}\textsubscript{SpatialAxiom} & 75.0 & 64.3 & 78.8 & 75.8 & 72.9 & 89.2 & 51.3 & 84.1 & \textbf{73.9}\\
\bottomrule
\end{tabular*}
\end{table*}

\begin{table*}[!t]
\centering\small
\caption{\textbf{Results on STI-Bench, UCS-Bench, and OVO-S-Bench.} \textbf{Bold} marks the best overall score of each benchmark among open-weight models. ``Avg.'' denotes the overall score of each benchmark. More details about the benchmark subcategories (\eg, ``Traj.'' and ``L1'') are provided in Appendix~\ref{app:benchmarks}. Proprietary models are shown in gray for reference. Subscripts denote the backbone VLM.}
\label{tab:secondary}
\setlength{\tabcolsep}{4pt}
\begin{tabular*}{\textwidth}{@{\extracolsep{\fill}}l*{11}{c}@{}}
\toprule
\multirow{2}{*}{Model} & \multirow{2}{*}{STI-Bench} & \multicolumn{5}{c}{UCS-Bench} & \multicolumn{5}{c}{OVO-S-Bench}\\
\cmidrule(lr){3-7}\cmidrule(l){8-12}
& & Traj. & Pos. & Prox. & Cat. & Avg. & L1 & L2 & L3 & L4 & Avg.\\
\midrule
\rowcolor{tablegroup}\multicolumn{12}{@{}l}{\textbf{\textit{Proprietary Models}}}\\
\gr{Gemini-2.5-Pro~\cite{comanici2025gemini25}} & \gr{41.4} & \gr{-} & \gr{-} & \gr{-} & \gr{-} & \gr{-} & \gr{-} & \gr{-} & \gr{-} & \gr{-} & \gr{-} \\
\gr{Gemini-3-Flash~\cite{google2025gemini3flash}} & \gr{-} & \gr{43.8} & \gr{38.0} & \gr{52.9} & \gr{38.9} & \gr{42.2} & \gr{-} & \gr{-} & \gr{-} & \gr{-} & \gr{-} \\
\gr{Gemini-3.1-Pro~\cite{google2026gemini31pro}} & \gr{49.5} & \gr{-} & \gr{-} & \gr{-} & \gr{-} & \gr{-} & \gr{61.92} & \gr{64.04} & \gr{55.90} & \gr{54.90} & \gr{59.19} \\
\gr{GPT-5~\cite{openai2025gpt5card}} & \gr{-} & \gr{44.5} & \gr{37.8} & \gr{55.4} & \gr{41.4} & \gr{43.7} & \gr{-} & \gr{-} & \gr{-} & \gr{-} & \gr{-} \\
\gr{GPT-5.4~\cite{openai2026gpt54}} & \gr{-} & \gr{-} & \gr{-} & \gr{-} & \gr{-} & \gr{-} & \gr{54.64} & \gr{57.59} & \gr{50.80} & \gr{40.53} & \gr{50.89} \\
\gr{GPT-5.5~\cite{openai2026gpt55}} & \gr{49.6} & \gr{-} & \gr{-} & \gr{-} & \gr{-} & \gr{-} & \gr{-} & \gr{-} & \gr{-} & \gr{-} & \gr{-} \\
\midrule
\rowcolor{tablegroup}\multicolumn{12}{@{}l}{\textbf{\textit{Open-weight General Models}}}\\
InternVL3.5-8B~\cite{wang2025internvl35} & 33.2 & 44.0 & 39.8 & 52.9 & 39.2 & 42.9 & 45.92 & 45.83 & 47.20 & 39.32 & 44.57\\
Qwen2.5-VL-7B~\cite{bai2025qwen25vl} & 32.1 & 41.6 & 40.8 & 51.3 & 42.5 & 43.4 & 40.67 & 45.51 & 45.86 & 44.70 & 44.19\\
Qwen3-VL-8B~\cite{bai2025qwen3vl} & 38.3 & 44.6 & 40.1 & 50.9 & 42.9 & 44.0 & 41.32 & 50.26 & 51.07 & 38.18 & 45.21\\
Qwen3.5-9B~\cite{qwen2026qwen35} & 33.8 & 51.3 & 32.8 & 48.5 & 36.5 & 40.9 & 47.47 & 49.37 & 50.20 & 36.61 & 45.91\\
\midrule
\rowcolor{tablegroup}\multicolumn{12}{@{}l}{\textbf{\textit{Open-weight Spatial Models}}}\\
Spatial-MLLM~\cite{wu2025spatialmllm} & 30.5 & 33.2 & 26.1 & 53.6 & 30.9 & 34.3 & 35.72 & 39.19 & 34.43 & 36.32 & 36.41\\
SenseNova-SI~\cite{cai2025sensenovasi} & 26.4 & 38.2 & 30.8 & 49.0 & 37.0 & 37.8 & 42.13 & 42.40 & 42.72 & 32.75 & 40.00\\
VG-LLM~\cite{zheng2025vgllm} & 29.3 & 34.6 & 35.0 & 51.9 & 35.9 & 38.3 & - & - & - & - & -\\
ViLaSR~\cite{wu2025vilasr} & 31.5 & 37.3 & 33.2 & 52.3 & 40.7 & 40.1 & - & - & - & - & -\\
Cambrian-S~\cite{yang2025cambrians} & 35.9 & 44.2 & 35.9 & 52.3 & 40.8 & 42.4 & 40.23 & 40.03 & 36.93 & 29.86 & 36.76\\
SpatialAxiom~\cite{lou2026spatialaxiom} & 39.0 & 50.8 & 37.5 & 49.2 & 35.5 & 41.8 & 41.56 & 50.78 & 47.46 & 32.67 & 43.12\\
\midrule
\rowcolor{tablegroup}\multicolumn{12}{@{}l}{\textbf{\textit{Spatial Reasoning Agents}}}\\
See\&Trek\textsubscript{Qwen3-VL-8B}~\cite{li2025seetrek} & 40.3 & - & - & - & - & - & - & - & - & - & -\\
Think3D\textsubscript{Qwen3-VL-8B}~\cite{zhang2026think3d} & 40.9 & - & - & - & - & - & - & - & - & - & -\\
ReTAC\textsubscript{Qwen3-VL-8B}~\cite{wu2026retac} & 44.5 & - & - & - & - & - & - & - & - & - & -\\
\midrule
\rowcolor{tablegroup}\multicolumn{12}{@{}l}{\textbf{\textit{Ours}}}\\
\method{}\textsubscript{Qwen3-VL-8B} & \textbf{46.3} & 46.7 & 42.3 & 52.1 & 44.6 & 45.8 & 48.49 & 53.70 & 53.89 & 40.51 & \textbf{49.14}\\
\method{}\textsubscript{SpatialAxiom} & 43.1 & 53.7 & 42.2 & 54.3 & 39.4 & \textbf{45.9} & 44.68 & 52.34 & 49.14 & 37.61 & 45.94\\
\bottomrule
\end{tabular*}
\end{table*}

\subsection{Reasoner: Answering with Verified Clues}
\label{sec:filter}

Acquisition stops when the Perceiver selects \textsc{Finish}, no useful action remains, or the budget runs out (Appendix~\ref{app:tools}).
The final answer is then produced in a single pass.

\paragraph{Evidence Gate.}
A rough 3D estimate is good enough to guide the search but may still be too noisy to answer with.
The Evidence Gate therefore passes only the measurements that meet three conditions:
\begin{equation}
\mathcal{R}=\{\,m \mid \mathrm{located}(m)\wedge\mathrm{valid}(m)\wedge\mathrm{stable}(m)\,\},
\label{eq:release}
\end{equation}
where $\mathrm{located}(m)$ means every object that $m$ uses has been located in 3D; $\mathrm{valid}(m)$ means the geometric rule $f$ applies to this question and gives a well-defined value; and $\mathrm{stable}(m)$ means the value is well supported, \ie, each object is backed by several views, the value stays stable when single views or subsets of views are removed, and a direction answer (\eg, left vs.\ right) does not lie too close to the border between two options (Appendix~\ref{app:gating}).
These are the three checks shown in Fig.~\ref{fig:overview}.
Measurements that fail only guide earlier search rounds and never reach the Reasoner.

\paragraph{Reasoner.}
The Reasoner receives the original benchmark input (the question, any answer options, and the baseline frames $\mathcal{U}$) together with the verified measurements $\mathcal{R}$ written as text with their objects and units, \eg, \emph{distance between the TV and the side table: 2.40\,m}.
It is instructed to check these values against the baseline frames before answering; if no measurement passes the gate, it answers from the original input alone.
Passing only these short verified measurements, instead of all newly read frames, gives the Reasoner 3D clues while keeping its visual input identical to the baseline (validated in Appendix~\ref{app:reasoner}).

\section{Experimental Evaluation}
\label{sec:experiments}

\subsection{Experimental Setup}

VSI-Bench is the primary evaluation: 5,130 questions covering eight spatial tasks in indoor scan videos~\citep{yang2025vsi}.
STI-Bench adds spatial-temporal questions on static measurement and dynamic motion in desktop, indoor, and outdoor videos~\citep{li2025stibench}.
UCS-Bench and OVO-S-Bench evaluate timestamped questions in streaming egocentric videos, where only frames up to the query timestamp are accessible~\citep{wang2026ucs,li2026ovos}.
We report each benchmark's official aggregate score and do not average scores across datasets.
Appendix~\ref{app:benchmarks} describes each benchmark and its categories.

The Perceiver (for grounding and decisions) and the Reasoner share the frozen VLM backbone named in each result table.
The Reasoner always receives the baseline input of the benchmark, which is 32 uniformly sampled frames on VSI-Bench and 30 frames on STI-Bench; on UCS-Bench and OVO-S-Bench, it receives 32 and 64 uniformly sampled frames, respectively, taken from the stream before the query time. Additional frames are used only for acquisition.
Acquisition is limited to at most five \textsc{Seek} rounds, 30 newly read frames, and a soft limit of 420 seconds per question; Appendix~\ref{app:tools} lists all limits and tool settings.

\subsection{Main Results}

\begin{figure*}[t]
\centering
\begin{minipage}[t]{0.48\textwidth}
\centering
\begin{tikzpicture}[baseline=(current axis.origin)]
\begin{axis}[abbar, xtick={0,...,4},
  xticklabels={Uniform\\32,Uniform\\64,Matched\\uniform,Random\\extra,\method{}}]
\abbar{abTanA}{0}{70.0}
\abbar{abTanB}{1}{69.3}
\abbar{abBluA}{2}{70.7}
\abbar{abBluC}{3}{71.1}
\abours{4}{73.9}
\abbase
\end{axis}
\end{tikzpicture}
\caption{\textbf{Ablation on frame acquisition} (VSI-Bench, SpatialAxiom). \emph{Matched uniform} and \emph{Random extra} read as many frames as \method{} ($\sim$52) and answer directly. Dashed line: 32-frame baseline (70.0).}
\label{fig:frames}
\end{minipage}\hfill
\begin{minipage}[t]{0.48\textwidth}
\centering
\begin{tikzpicture}[baseline=(current axis.origin)]
\begin{axis}[abbar, xtick={0,...,3},
  xticklabels={Random,Whole\\range,Semantic,Map-\\anchored}]
\abbar{abBluA}{0}{70.4}
\abbar{abBluB}{1}{70.9}
\abbar{abBluC}{2}{71.3}
\abours{3}{73.9}
\abbase
\end{axis}
\end{tikzpicture}
\caption{\textbf{Ablation on window placement} (VSI-Bench, SpatialAxiom). Only the placement of search windows varies; all other components follow the full \method{}. Dashed line: 32-frame baseline (70.0).}
\label{fig:windows}
\end{minipage}

\vspace{8pt}
\begin{minipage}[t]{0.48\textwidth}
\centering\small
\captionof{table}{\textbf{Ablation study on pipeline components.} GM: geometric measurement; AA: active acquisition; MG: map guidance; MF: map feedback; EG: Evidence Gate.}
\label{tab:components}
\setlength{\tabcolsep}{2pt}
\renewcommand{\arraystretch}{0.9}
\begin{tabularx}{\linewidth}{*{5}{>{\centering\arraybackslash}X}r}
\toprule
GM & AA & MG & MF & EG & VSI-Bench\\
\midrule
\xmark & \xmark & \xmark & \xmark & \xmark & 70.0\\
\cmark & \xmark & \xmark & \xmark & \xmark & 69.4\\
\cmark & \cmark & \xmark & \xmark & \xmark & 70.3\\
\cmark & \cmark & \cmark & \xmark & \xmark & 71.4\\
\cmark & \cmark & \cmark & \cmark & \xmark & 73.1\\
\midrule
\rowcolor{tablegroup}\cmark & \cmark & \cmark & \cmark & \cmark & 73.9\\
\bottomrule
\end{tabularx}
\end{minipage}\hfill
\begin{minipage}[t]{0.48\textwidth}
\centering\small
\captionof{table}{\textbf{Ablation study on map guidance and feedback.} GM, AA, and EG stay on; without MG, windows follow semantic cues or source-view timestamps.}
\label{tab:core}
\setlength{\tabcolsep}{4pt}
\renewcommand{\arraystretch}{1.22}
\begin{tabularx}{\linewidth}{>{\raggedright\arraybackslash}Xccr}
\toprule
Variant & MG & MF & VSI-Bench\\
\midrule
Neither & \xmark & \xmark & 70.6 \\
Guidance only & \cmark & \xmark & 71.5\\
Feedback only & \xmark & \cmark & 71.3\\
\midrule
\rowcolor{tablegroup}Full loop & \cmark & \cmark & 73.9\\
\bottomrule
\end{tabularx}
\end{minipage}
\end{figure*}

Without any training, \method{} improves both a general VLM (Qwen3-VL-8B) and a specialized spatial MLLM (SpatialAxiom) across all four benchmarks.
On VSI-Bench (Table~\ref{tab:main}), \method{} raises SpatialAxiom from 70.0 to 73.9 and improves every task, with the largest gains on appearance order (+7.9), route planning (+6.0), and absolute distance (+5.7); it also surpasses GPT-5.4 (55.5) and GeoThinker (72.6).
With Qwen3-VL-8B, the average rises from 56.6 to 63.8, improving seven of eight tasks—led by relative direction (+16.4) and room size (+13.6)—while object size dips slightly (74.6 to 73.7) due to box-extent sensitivity on truncated objects.
Explicit 3D frames and room hulls supply missing spatial priors while targeted search adds temporal and multi-view evidence; remaining gaps to specialized models on counting (SpatioLM) and routing (OneCanvas) reflect our training-free bound from read frames and landmark abstraction.

On the three additional benchmarks (Table~\ref{tab:secondary}), \method{} improves the overall score of both backbones: by 4.1, 4.1, and 2.8 points on STI-Bench, UCS-Bench, and OVO-S-Bench with SpatialAxiom, and by 8.0, 1.8, and 3.9 points with Qwen3-VL-8B.
Both backbones also improve in all four categories of UCS-Bench and at all four levels of OVO-S-Bench.
Among 7B--9B open-weight models, \method{} achieves the best overall score on all three benchmarks, and on UCS-Bench it also surpasses the evaluated proprietary models.
Notably, $\text{\method{}}_{\text{Qwen3-VL-8B}}$ even outperforms $\text{\method{}}_{\text{SpatialAxiom}}$ on STI-Bench and OVO-S-Bench, as the general backbone follows structured agent prompts more reliably across diverse outdoor and streaming domains once geometric measurement is offloaded to tools.

\subsection{Ablation Study}
\label{sec:analysis}

We ablate \method{} on VSI-Bench with SpatialAxiom around three questions.
\textbf{(1)} Does the gain simply come from reading more frames?
\textbf{(2)} Does the 3D map tell the agent where to look?
\textbf{(3)} What does each module contribute, and do the two directions of the loop need each other?

\noindent\textbf{(1) Reading more frames does not explain the gain.}
This experiment tests whether the gain comes from \emph{which} frames \method{} reads or simply from \emph{how many}.
We compare \method{} with direct answering from more frames (Fig.~\ref{fig:frames}).
Uniformly sampling 64 frames even lowers the baseline from 70.0 to 69.3, possibly because redundant views dilute visual attention.
On average, \method{} reads $\sim$20 extra frames on top of the 32 baseline frames ($\sim$52 in total); yet feeding the same total number of frames via uniform sampling (\emph{Matched uniform}, 70.7) or by adding random frames to the 32 baseline frames (\emph{Random extra}, 71.1) still falls at least 2.8 points below \method{} (73.9).
The gain therefore comes from choosing the right views, not from reading more of them.

\noindent\textbf{(2) Map-anchored windows find the missing views.}
This experiment isolates the window search of the Reconstructor (step~5 in Fig.~\ref{fig:overview}): Fig.~\ref{fig:windows} keeps the full agent fixed and varies only how search windows are placed (Appendix~\ref{app:windows}).
Random windows of matched length reach only 70.4, showing that where to look matters more than reading extra frames.
Searching the whole video range (70.9) or around semantically similar frames (71.3) helps only marginally, as visually similar frames often repeat already-observed angles.
Anchoring windows via reconstructed cameras reaches 73.9 (+2.6 over semantic search), confirming that the 3D map tells the agent where missing views lie.

\noindent\textbf{(3) Map guidance and feedback drive most of the gain.}
Table~\ref{tab:components} measures the contribution of each module by adding one capability at a time onto the 32-frame baseline (Appendix~\ref{app:components}).
GM is the Perceiver's measurement on the map (step~2), AA lets the agent read new frames, MG is the map-anchored window search (step~5), MF is the joint map update (step~6), and EG is the Evidence Gate (Sec.~\ref{sec:filter}).

Geometric measurement (GM) on the baseline frames alone drops accuracy to 69.4 because 3D boxes built from too few views yield misleading values, and active acquisition (AA) driven by semantic cues barely recovers the baseline (70.3).
Map guidance (MG), which anchors search windows via reconstructed cameras instead of semantic cues, adds 1.1 points (71.4), while map feedback (MF), which jointly updates the 3D map after each round instead of deferring reconstruction to the end, adds 1.7 points (73.1).
Finally, EG adds 0.8 points (73.9) by filtering unverified estimates; Appendix~\ref{app:reasoner} shows the Reasoner gains from gated measurements rather than raw acquired frames.

\noindent\textbf{Guidance and feedback are complementary.}
Table~\ref{tab:core} crosses MG and MF while keeping GM, AA, and EG enabled under identical budgets.
MG and MF are the two directions of the loop in Fig.~\ref{fig:overview}: MG lets understanding guide reconstruction by choosing where to read, and MF lets reconstruction drive understanding by updating the map that the next measurement uses.

Enabling either alone adds under one point (71.5 and 71.3 vs.\ 70.6), whereas combining both reaches 73.9 (+3.3), over double their individual sum.
Without MF, search keeps using the initial map; without MG, the updated map cannot steer later searches, confirming both directions must drive each other.

\section{Conclusion}
\label{sec:conclusion}

We presented \method{}, a training-free agent in which 3D reconstruction and spatial understanding drive each other through recursive 3D-guided evolution for video spatial reasoning.
Without any training, \method{} improves both a general and a spatial VLM backbone and achieves the best open-weight results across four spatial reasoning benchmarks.
Ablations confirm that these gains stem from map-guided view acquisition and gated 3D measurements rather than from reading more frames.
Future work could extend this loop to embodied settings, where the agent can move the camera instead of searching a recorded video.

\paragraph{Limitations.}
\method{} relies on a frozen VLM to follow structured prompts and on external reconstruction, depth, and segmentation tools, whose errors can still affect its measurements.
Multi-round joint reconstruction also adds test-time latency over single-pass inference.

{
    \small
    \bibliographystyle{ieeenat_fullname}
    \bibliography{main}
}

\clearpage
\maketitlesupplementary
\setcounter{figure}{0}
\setcounter{table}{0}
\setcounter{equation}{0}
\renewcommand{\thefigure}{S\arabic{figure}}
\renewcommand{\thetable}{S\arabic{table}}
\renewcommand{\theequation}{S\arabic{equation}}
\setcounter{dbltopnumber}{4}
\renewcommand{\dbltopfraction}{0.9}
\renewcommand{\textfraction}{0.08}
\appendix
This appendix groups the material by its role in reproducing and evaluating the method: method details (Appendix~\ref{app:methoddetails}), geometric operators (Appendix~\ref{app:operators}), implementation (Appendix~\ref{app:tools}), benchmarks (Appendix~\ref{app:benchmarks}), additional ablations (Appendix~\ref{app:ablations}), prompts (Appendix~\ref{app:prompts}), and qualitative case studies (Appendix~\ref{app:cases}).

\section{Method Details}
\label{app:methoddetails}

\subsection{Agent State and Control Flow}
\label{app:method}
This section collects the details of the control loop that Sec.~\ref{sec:method} summarizes, and Algorithm~\ref{alg:loop} gives the complete recursive cycle.

\renewcommand{\thealgorithm}{S\arabic{algorithm}}
\begin{algorithm}[t]
\caption{Recursive cycle of \method{}. A window is chosen before its frames are read, poses of new frames are estimated only after acquisition, and \textsc{Inspect} reads no new frames.}
\label{alg:loop}
\small
\begin{algorithmic}[1]
\Require video $V$, question $q$, accessible times $\mathcal{T}_q$, budgets
\State $\mathcal{U}\gets$ baseline frames; $\tau_q\gets$ task specification of $q$ \Comment{Sec.~\ref{sec:init}}
\State $\mathcal{G}_0\gets$ initial frames from $\mathcal{U}$; reconstruct $\mathcal{G}_0$; $t\gets 0$
\State ground objects; $m_0,D_0\gets$ measure and diagnose \Comment{Sec.~\ref{sec:init}}
\While{a budget remains}
\State $A_t\gets$ actions offered for $D_t$
\If{$A_t=\varnothing$} \State \textbf{break} \EndIf
\State $a_t\gets$ Perceiver decision over $A_t$
\If{$a_t=\textsc{Finish}$} \State \textbf{break}
\ElsIf{$a_t=\textsc{Seek}$} \Comment{Sec.~\ref{sec:windows}}
\State $W\gets$ anchored (or fallback) window \Comment{Eq.~(\ref{eq:window})}
\State read unread frames in $W$; $\mathcal{E}^{\mathrm{new}}\gets$ retained frames
\Else \Comment{\textsc{Inspect}, Sec.~\ref{sec:perceiver}}
\State re-detect or re-match; $\mathcal{E}^{\mathrm{new}}\gets$ frames to add
\EndIf
\State $\mathcal{G}_{t+1}\gets\mathcal{G}_t\cup\mathcal{E}^{\mathrm{new}}$; reconstruct jointly if changed
\State $m_{t+1},D_{t+1}\gets$ measure and diagnose; $t\gets t+1$
\EndWhile
\State $\mathcal{R}\gets$ measurements that pass the Evidence Gate \Comment{Eq.~(\ref{eq:release})}
\State \Return Reasoner(question, options, $\mathcal{U}$, and $\mathcal{R}$ as text) \Comment{Sec.~\ref{sec:filter}}
\end{algorithmic}
\end{algorithm}

\paragraph{State and frame sets.}
The 3D map $\mathcal{M}$ of Sec.~\ref{sec:windows} is stored at round $t$ as the agent state
\begin{equation}
\mathcal{S}_t=(\mathcal{F}_t,\mathcal{C}_t,\mathcal{O}_t,\mathcal{B}_t,\mathcal{H}_t),
\label{eq:state}
\end{equation}
where $\mathcal{F}_t$ is the ledger of decoded frames with their clips, timestamps, and uses; $\mathcal{C}_t$ holds reconstructed cameras with intrinsics, poses, depth, confidence, scale, gravity, and map version; $\mathcal{O}_t$ holds object observations with masks, points, boxes, source frames, and association groups; $\mathcal{B}_t$ binds each question role (the part an object plays in the question, \eg, the standing, facing, or queried object in a relative-direction question) to a 3D instance and records unresolved roles; and $\mathcal{H}_t$ records executed actions, failures, inspected source views, and retries. Source links let every estimate be traced to the frames it depends on. The state is built for each question and does not persist across videos.
The Reconstructor keeps four overlapping frame sets apart: the \emph{baseline frames} $\mathcal{U}$ (initially sampled and given to the Reasoner); the \emph{candidate frames} $\mathcal{P}_t$ decoded during \textsc{Seek} (including those later discarded); the \emph{retained frames} $\mathcal{E}_t$ (selected from $\mathcal{P}_t$ by SigLIP retrieval); and the \emph{reconstruction set} $\mathcal{G}_t\subseteq\mathcal{F}_t$ that is reconstructed jointly and updated as $\mathcal{G}_{t+1}=\mathcal{G}_t\cup\mathcal{E}_t^{\mathrm{new}}$. Only decoded frames can enter the reconstruction.

\paragraph{Task specification.}
Before any object is localized, the Perceiver converts the question, the options, and benchmark-specific task instructions into a task specification (called the task contract in the prompts of Appendix~\ref{app:prompts})
\begin{equation}
\begin{aligned}
\tau_q=(&\text{quantity},\text{unit},\text{roles},\text{reference},\\
&\text{target times},\text{option mapping}).
\end{aligned}
\label{eq:contract}
\end{equation}
Routing from text precedes visual grounding, so the requested quantity is not redefined by whichever object happens to be visible. A relative-direction question requires standing, facing, and queried roles, whereas a camera-displacement question requires the camera as its subject, a unit, and fixed start and end times; the camera role must not be bound to a moving object in the frame. Task routing follows one protocol across benchmarks and loads benchmark-specific task instructions.

The specification decides which sampled frames are reconstructed first. For object roles, the Perceiver proposes overview frames likely to contain each role, and SigLIP retrieval on the role name~\citep{zhai2023siglip} contributes further candidates; the two lists are interleaved, and two source views per role initialize the evidence. The initial reconstruction set holds at most 16 frames: these source views followed by frames that extend temporal coverage for object questions, and the target times with their neighborhoods for camera questions.

\paragraph{Identity binding and estimates.}
Geometric compatibility alone does not establish semantic identity. Detection proposes category candidates, 3D association proposes which observations belong to one instance, and the Perceiver decides whether an instance is the one the question asks about. It makes this decision from source crops, full-frame context, and proposed 3D groups, and records unresolved identities instead of guessing.
Besides its value, each estimate stores its operator, unit, status, roles, source frames, views, and sensitivity. An unmeasurable quantity is returned as unavailable with a reason, never as zero.

Each quantity has its own geometric operator; for example, absolute distance is the minimum separation of two fitted gravity-aligned boxes, relative direction is the bearing of the target in the frame defined by the standing and facing roles, and ego-motion quantities (displacement, average speed, and instantaneous speed) are computed from the reconstructed camera trajectory at, between, or around the target times. Appendix~\ref{app:operators} defines all operators, and Appendix~\ref{app:diagnosis} details the leave-one-view-out and subset-reconstruction sensitivity checks.

\paragraph{Decision.}
After each measurement, the Perceiver decides how to address the current missing clue. Tools first generate the actions that can address the missing clues of Sec.~\ref{sec:init} (called deficits in the prompts), and the VLM then selects one through its decision prompt. The prompt receives a structured card with the task, the current estimates, the missing clues, the offered actions, the remaining budget, and previous actions with their outcomes, together with the Reconstructor's bird's-eye view when it can be rendered. Through a constrained schema, the Perceiver chooses \textsc{Seek} to decode frames in an offered window, \textsc{Inspect} to work on frames already read, or \textsc{Finish} to end acquisition. Each task offers only the actions it supports, and the loop ends without a decision when no action is offered. The same decision step follows every later update, so each action depends on the evidence acquired so far.

\paragraph{Window construction.}
If the anchor has no reconstructed neighbor on one side, the clip or query-time boundary is used in place of $t^{-}$ or $t^{+}$. Each window records its missing clue, anchor, map version, and intended evidence. When no usable location or camera exists, search falls back to the accessible temporal range; poses of unread frames are never assumed, and whether an unread frame is useful is known only after it is decoded.
For an appearance-order question, the missing clue is temporal: an object's first sighting is uncertain while earlier, unread parts of the video may already view it. Once the object is mapped, the Reconstructor projects its location into the reconstructed cameras that precede its earliest detection. Cameras whose view contains this location anchor windows by Eq.~(\ref{eq:window}), so the map points to the earlier times at which the object could already have been visible. An object that has not been located in any frame has no location to project, and its search falls back to the unread parts of the accessible range. Detections in the acquired frames update the first-sighting times, and the frames that show a role enter the reconstruction set and are jointly reconstructed, so later windows are proposed from the updated cameras.

\paragraph{Frame retention.}
Window selection and frame retention operate at different levels:
\begin{equation}
\begin{aligned}
\mathcal{W}_t&=\mathrm{Anchor}(D_t,\mathcal{C}_t),\\
\mathcal{E}_t^{\mathrm{new}}&=\mathrm{Retain}\bigl(\mathrm{Read}(W_t),q\bigr),\quad W_t\in\mathcal{W}_t.
\end{aligned}
\label{eq:promotion}
\end{equation}
Here $D_t$ denotes the missing clues found at round $t$.
For object questions, a seek decodes up to six unread timestamps in the selected window. SigLIP ranks these newly read frames by similarity to the role names of the missing clue~\citep{zhai2023siglip}, near-duplicates are removed by temporal proximity and feature similarity, and at most six frames are retained. For camera questions, frames are selected by target-time support or unread coverage and enter the camera reconstruction set directly, without semantic ranking. Discarded frames still count against the decoding budget.

\paragraph{Map update and inspection.}
The Perceiver grounds the roles of the missing clue in the retained frames, and frames that show them enter the reconstruction set. The Reconstructor then reconstructs the whole reconstruction set again, re-lifts historical masks, and re-associates instances, instead of appending points to fixed poses. Bindings are revisited when the update changes a role's candidate groups, and estimates are recomputed. Because different map versions may use different coordinates, they are compared only through the quantities they define.
A missing role triggers detection and segmentation on read frames ranked for that role. A binding conflict sends the affected masks back to the binding prompt, which rechecks them from their crops and context. A role that has been accepted in images but is absent from the map offers its source frames to the reconstruction set; because this changes geometry, it goes through the map update of Sec.~\ref{sec:update} without reading new video. These inspections are generated by the tools from the current missing clues, and the Perceiver selects among them rather than composing new tools. The operators themselves follow from the task specification and do not change across rounds. Each inspection is executed at most once in the same form, since an unchanged repeat adds no evidence. Camera questions have no object layer and offer no inspections, so they evolve through the Reconstructor alone.

\paragraph{Termination and handoff.}
The VLM does not answer during the rounds; each round ends with a decision rather than an answer. Acquisition stops when the Perceiver chooses \textsc{Finish}, when no action is offered, or when a budget is exhausted: at most five seeks and five map updates, eight decisions per map version, 30 newly decoded frames, or a soft time limit of 420 seconds. The number of rounds is therefore not fixed, and no intermediate answer is selected or voted on. Whichever condition stops the loop, the terminal state is the latest map with its measurements and missing clues, and the answer is produced once from this state: the Evidence Gate filters the terminal estimates, and the Reasoner answers.
Counts are released as the number of observed instances, and one-sided bounds are withheld.
Newly acquired frames, map renderings, rejected values, and grounding notes do not reach the Reasoner.

\subsection{Support Diagnosis and Map-Anchored \mbox{Seeking}}

\label{app:diagnosis}

Local support is collected within radius
\begin{equation}
r_o=\max(0.02\,\mathrm m,\;0.05\|\mathbf e_o\|_2),
\end{equation}
where $\mathbf e_o$ contains fitted object extents.
For each critical location of an estimate (\eg, a closest-box point or a route endpoint), the diagnostic records the number of nearby points from each source view and the nearest observed point.
Such a location is computed from fitted boxes, so it may lie where no surface was observed.
In that case, the nearest observed point is projected into the cameras instead: the Reconstructor switches to it when the computed location projects into no camera with nearby support, or when it conflicts with depth while the nearest observed point does not.

The leave-one-view-out check holds cameras and all other objects fixed, refits the selected object's remaining points, and recomputes the requested operator.
Invalid refits and valid numerical changes are recorded separately.
Numerical missing clues use the larger of a relative and an absolute tolerance.
Local point counts inform the choice of projection basis.
Visual missing clues about occlusion, extent, and identity reported by the grounding prompts supplement the geometric triggers.

Anchor ranking is lexicographic: fewer previous visits of the anchor for the same missing clue, absence of depth conflict, directional novelty, projected separation, then deterministic frame-ID tie-breaking.
Depth conflict uses a tolerance of $\max(0.15\,\mathrm m,0.1z)$; missing depth remains unknown.
At most two anchors are exposed per missing clue and six window cards overall.
Boundary windows stop at the legal clip or query boundary.
Repeated visits prioritize unread timestamps.
Retention ranks the frames newly decoded for the selected window, with deterministic timestamp tie-breaking after similarity and deduplication criteria.

A leave-one-view-out change is compared with the tolerance $\max(0.1|m|,0.05\,\mathrm m)$ for distance and $\max(0.1|m|,3\,\mathrm{cm})$ for size.
Direction uses a $15^\circ$ angular change or a change of answer category, and flags a margin below $15^\circ$ from a category boundary.

\paragraph{Camera windows and checks.}
For camera quantities with missing endpoint or local support, windows are generated around the fixed target times and record the nearby known cameras.
When scale or trajectory is unstable, a segment between known cameras $a$ and $b$ is ranked by
\begin{equation}
\mathrm{score}(a,b)=\bigl(\|\mathbf p_b-\mathbf p_a\|_2+1-\hat{\mathbf z}_a^\top\hat{\mathbf z}_b\bigr)\,\frac{\Delta s_{\mathrm{unread}}}{s_b-s_a},
\end{equation}
where $\hat{\mathbf z}$ is the camera forward direction, $s_a$ and $s_b$ are the camera times, and $\Delta s_{\mathrm{unread}}$ is the longest unread interval in the segment.
This heuristic combines a translation and a rotation term without a common physical unit; it lets the map, and not only the longest temporal gap, influence segment selection.
Target times must be covered by decoded frames, with one exception at the end of the accessible range: a target time at most one native frame interval after the last decoded frame may use that frame, and both the target and the actual time are recorded. Gaps inside the range get no such exception, and speeds are still divided by the stated duration (or by $2h$), not by the time between the frames used.
Because removing an intermediate frame leaves displacement endpoints unchanged, camera quantities use a subset check instead of single-view removal: it keeps the frames needed at the target times, reconstructs a different subset $\mathcal{G}_t'$ of the remaining support, and compares the requested quantity $m(\cdot)$ on the two reconstructions:
\begin{equation}
r_{\mathrm{cam}}=\frac{\bigl|m(\mathrm{Recon}(\mathcal{G}_t'))-m(\mathrm{Recon}(\mathcal{G}_t))\bigr|}{\max\bigl(|m(\mathrm{Recon}(\mathcal{G}_t))|,0.01\bigr)}.
\label{eq:camsens}
\end{equation}
This check reruns reconstruction only for candidates that pass the preliminary checks and is counted separately in the reconstruction budget. Numerical quantities use a threshold of 0.25 and mounting orientation an angular threshold of $15^\circ$; metric quantities must also pass the scale check on both the main and the subset reconstruction. Neither leave-one-view-out nor subset checks can exclude errors shared by all views, such as a common scale error, a wrong identity, or persistent occlusion.

\subsection{Object Consolidation and View Admission}

\label{app:admission}

\paragraph{Per-view cleanup.}
Before a view contributes to an object, its mask is eroded by 2 pixels unless fewer than half of its pixels would remain.
Pixels whose $3\times3$ depth neighborhood has a relative range above $\delta=0.03$ are removed as depth discontinuities, and so are the 10\% least confident valid pixels of the frame; the threshold is a per-frame quantile, so it does not depend on the confidence scale of the reconstructor.
The remaining pixels are split into 4-connected components whose neighboring depths differ by at most 10\%.
The largest component is kept, together with every component that has at least 30\% of its size or a median depth within 15\% of its median depth.

\paragraph{Floor removal.}
The map is sampled every fourth pixel and lifted, and heights are taken along the shared up vector.
Among the lowest 30\% of the heights, the densest 2\,cm layer is accepted as the floor when it holds at least 3\% of all sampled points and the median camera lies 0.5--2.5\,m above it; otherwise no floor is assumed.
For an object that is not floor-like (floor, rug, carpet, mat), points within 3\,cm of the floor are removed unless they lie within 3\,cm, horizontally, of a point of the same object above that band.
Removal is skipped when fewer than 20\% of the object's points would remain.

\paragraph{Fragment fusion.}
When several groups, or several masks of one frame, are bound to a role, the parts are fused only if their boxes are connected by closest-box distances of at most 0.3\,m, masks from one frame touch after a 3-pixel dilation, and, for a size question, the fused longest edge does not exceed the upper end of the category prior by more than a factor of 1.5.
Otherwise the role remains unmapped, and the diagnostic reports the conflicting parts so that the Perceiver can inspect them.

\paragraph{Cross-view consistency.}
Let $P_i$ be the filtered points of view $i$ for object $o$, and let $\mathcal V_o^{-i}$ be the other reconstructed views of $o$.
Masks of the same object in one frame are combined before the test.
A point $\mathbf p\in P_i$ with positive depth that projects inside the image of view $j$ at a pixel with valid depth is visible in $j$ if it is not behind the observed surface,
\begin{equation}
z_j(\mathbf p)\leq Z_j\bigl(\pi_j(\mathbf p)\bigr)+\epsilon,
\end{equation}
where $Z_j$ is the depth at the projected pixel and $\epsilon$ is a depth tolerance defined below.
A visible point is consistent with view $j$ if it falls inside the mask of $o$ in $j$, dilated by 2 pixels, and is not clearly in front of the local surface,
\begin{equation}
z_j(\mathbf p)\geq Z^{\min}_j\bigl(\pi_j(\mathbf p)\bigr)-\epsilon,
\end{equation}
where $Z^{\min}_j$ is the minimum valid depth over a $3\times3$ neighborhood, and $\epsilon=\max(\epsilon_{\mathrm{abs}},\epsilon_{\mathrm{rel}}\,Z_j)$ with $\epsilon_{\mathrm{abs}}=0.05$\,m and $\epsilon_{\mathrm{rel}}=0.05$.
The consistency ratio of view $i$ is the fraction of its visible point--view pairs over $\mathcal V_o^{-i}$ that are consistent.
View $i$ is admitted when this ratio is at least $\rho=0.5$; a view with fewer than 200 visible pairs is not judged and stays admitted, and if every view fails, the one with the highest ratio is kept.
Within the admitted views, a point is kept when it is visible in no other view or consistent with at least half of the views in which it is visible, and only the depth-connected components that contain such confirmed points remain.
A point clearly in front of another view's observed surface occupies space that view saw as empty. With a single source view, only per-view cleanup applies.
Admission is re-evaluated after each map update, so a view rejected early can be admitted once other views of the object become available.

\subsection{Evidence Gate}
\label{app:gating}

\paragraph{Release rules.}
The Evidence Gate applies operator-specific rules rather than a single leave-one-view-out threshold.
\begin{itemize}[leftmargin=*,itemsep=2pt,topsep=2pt]
\item \textbf{Distance.} Every role is bound to one consolidated object with at least two admitted source views; all leave-one-view-out refits are valid and within the diagnostic tolerance $\epsilon_o=\max(0.1|m|,0.05\,\mathrm m)$; the two boxes are at least 5\,cm apart; and for release, each role passes the stricter gate screening ratio $\sigma_o/\epsilon_o\leq0.5$. An individually eligible relative distance is released, but a comparison with an unavailable option is marked incomplete and does not supply a complete ranking.
\item \textbf{Direction.} Roles are bound with multiple views, the angle and category are stable under the leave-one-view-out check within $15^\circ$, and the bearing lies at least $15^\circ$ from a category boundary. A withheld direction value also withholds its category label.
\item \textbf{Route.} Landmarks are mapped with multiple source views per role, all leave-one-view-out checks pass, and turn categories are stable with a boundary margin.
\item \textbf{Room size.} The geometry is metric, the area is finite and positive, and at least 100 points from at least two frames lie in the height band; unread intervals along the camera sweep are flagged as unverified room coverage to guide seeking, and the area remains stable under the leave-one-view-out check.
\item \textbf{Appearance order.} First detections and earlier inspections without detection form at least one separable ordered group; a failed detection does not imply that an object is absent.
\item \textbf{Size and count.} Both are computed for diagnosis, and a size outside the category prior $[\ell/1.5,\;1.5\,u]$ becomes an implausible-value missing clue, where $\ell$ and $u$ are the lower and upper bounds of the category size prior from Prompt~2; a size is released when it has at least two admitted source views, the leave-one-view-out check changes it by at most $\max(0.1|m|,3\,\mathrm{cm})$, at least one view is not cut by the image border, and the value lies within this range; a count is released as the number of observed instances, with a note that objects in unread parts of the video are not included.
\item \textbf{Camera displacement.} Target times are supported, the metric scale is reliable, and the subset check passes.
\item \textbf{Average speed.} In addition, consecutive decoded times in $[a,b]$ are at most a fixed gap $\delta_{\mathrm{gap}}$ apart, so the integrated path does not cut a turn short.
\item \textbf{Instantaneous speed.} In addition to the displacement conditions, the local neighborhood contains at least five decoded times with consecutive gaps of at most 0.125\,s.
\item \textbf{Mounting orientation.} Planar motion is at least 0.05\,m, its directional concentration is at least 0.8, the category margin is at least $10^\circ$, and the subset angle changes by at most $15^\circ$.
\end{itemize}
The ratio 0.5 is an empirical screening threshold, not a confidence level.
One-sided bounds on other quantities are withheld.
Truncation at the image border is treated as affecting extent, so it blocks sizes, while position-based quantities remain subject to their own checks; this is an empirical policy rather than a guarantee.
A withheld record keeps its operator, roles, unit, source views, and the failed condition for the Perceiver, but it is not passed to the Reasoner.

\paragraph{Unresolved roles.}
A role that remains unmapped after three acquisition actions directed at it ends the search for that role.
The Perceiver's decision card includes a bird's-eye view rendered from the reconstructed points, the camera path, and the boxes of the mapped roles, and lists the unresolved roles; missing objects are never drawn, and no value is computed for them.
These renderings and notes are not passed to the Reasoner.

\section{Coordinates and Geometric Operators}
\label{app:operators}

\paragraph{Coordinates and source provenance.}
Instance masks are resized into the geometry image coordinates before backprojection.
With camera intrinsics $K$, pixel $\tilde{\mathbf u}$, and camera $z$-depth $d$, a point in the shared coordinates is
\begin{equation}
\mathbf p_{\mathrm w}
=R_{\mathrm{wc}}\bigl(dK^{-1}\tilde{\mathbf u}\bigr)+\mathbf t_{\mathrm{wc}}.
\end{equation}
Each point retains its frame, instance observation, and geometry version.
Camera-to-world rotations transform the GeoCalib up estimates into the shared frame.
The consensus takes the normalized median of these vectors and averages the vectors whose cosine with it exceeds 0.7.
A horizontal rectangle is fitted in the plane perpendicular to the shared up vector, with vertical extent obtained from projected point coordinates.
Two observations of the same category from different frames are merged into one instance when at least 10\% of the 3\,cm voxels of the smaller one lie within 1.8 voxels of the larger one; observations from one frame are never merged. This rule associates detections across frames into instances; combining several masks of one frame that are bound to the same role is a separate, later step (fragment fusion, Appendix~\ref{app:admission}).
Box extents use the 2nd and 98th percentiles of the projected point coordinates.
All points and boxes used in one relation must have a common coordinate frame.

\paragraph{Nearest-box distance.}
For boxes $A$ and $B$, let $\mathbf c$, $R$, and $\mathbf w$ denote their centers, rotations, and half-extents.
The distance operator solves
\begin{equation}
d(A,B)=\min_{\mathbf x,\mathbf y}\,
\|\mathbf c_A+R_A\mathbf x-\mathbf c_B-R_B\mathbf y\|_2,
\end{equation}
subject to $-\mathbf w_A\leq\mathbf x\leq\mathbf w_A$ and $-\mathbf w_B\leq\mathbf y\leq\mathbf w_B$.
The bounded least-squares solution provides the distance and closest box points.
Relative-distance questions apply this operator to every available candidate and the same reference instance.
Missing candidates remain unavailable.
The longest fitted box edge defines size, with an explicit conversion to the requested units.

\paragraph{Relative direction.}
Let $\mathbf c_A$, $\mathbf c_B$, and $\mathbf c_C$ denote standing, facing, and queried centers, and let $\mathbf u$ be unit up.
The reference frame and target bearing are
\begin{align}
\mathbf f&=\operatorname{normalize}\!\left[(I-\mathbf u\mathbf u^\top)(\mathbf c_B-\mathbf c_A)\right],\\
\mathbf r&=\operatorname{normalize}(\mathbf f\times\mathbf u),\\
\theta&=\operatorname{atan2}\!\left(\mathbf r^\top(\mathbf c_C-\mathbf c_A),
\mathbf f^\top(\mathbf c_C-\mathbf c_A)\right).
\end{align}
The benchmark-specific boundaries map this bearing to the available answer options.
Facing denotes the direction from $A$ toward $B$, not the intrinsic orientation of $B$.
Degenerate reference vectors yield unavailable estimates.
Metric scale is necessary for distance and size, while direction requires a consistent reference frame.

\paragraph{Route.}
The Perceiver binds every landmark named in the route (the start, the facing landmark, the intermediate waypoints, and the goal) to a mapped instance, and the turns are computed from the instance centers.
Let $\mathbf c_0,\dots,\mathbf c_K$ denote the waypoint centers in route order, and let the initial heading $\mathbf h_0$ be the unit horizontal vector pointing from $\mathbf c_0$ toward the facing landmark.
For $1\leq k<K$, the heading on arrival at waypoint $k$ is $\mathbf h_k=\operatorname{normalize}[(I-\mathbf u\mathbf u^\top)(\mathbf c_k-\mathbf c_{k-1})]$, and for $0\leq k<K$, the turn toward the next waypoint is
\begin{equation}
\begin{split}
\theta_k&=\operatorname{atan2}\!\left((\mathbf h_k\times\mathbf u)^\top\mathbf g_k,\;\mathbf h_k^\top\mathbf g_k\right),\\
\mathbf g_k&=(I-\mathbf u\mathbf u^\top)(\mathbf c_{k+1}-\mathbf c_k).
\end{split}
\end{equation}
The benchmark-specific boundaries map each $\theta_k$ to a turn option, and the resulting turn sequence is released as text.
As for relative direction, the route requires a consistent reference frame but not metric scale.

\paragraph{Room size.}
Points between 0.1\,m below and 2.2\,m above the detected floor are projected onto the horizontal plane; without a usable floor, all reconstructed points are used.
Each horizontal axis is trimmed by 1\% at both ends, and the area of the 2D convex hull is reported.
This value estimates the horizontal extent of the room: the hull can overfill a concave room, and incomplete observation can underestimate it.

\paragraph{Count.}
Observations of the queried category are associated across views in 3D with the merging rule above, and the count is the number of distinct instances, so an object seen in several frames is counted once.
The count covers only the instances observed in the frames read.

\paragraph{Appearance order.}
The first-sighting time of each role is the earliest decoded timestamp at which it is detected, and the roles are ordered by these times.
Before the order is released, acquisition searches the earlier unread intervals in which a role may already be visible (Sec.~\ref{sec:windows}).

\paragraph{Camera quantities.}
For ego-motion questions with camera position $\mathbf p(s)$ at time $s$, displacement, instantaneous speed, and average speed are
\begin{equation}
\begin{split}
d(a,b)&=\|\mathbf p(b)-\mathbf p(a)\|_2,\\
v_h(s)&=\frac{\|\mathbf p(s+h)-\mathbf p(s-h)\|_2}{2h},\\
v(a,b)&=\frac{1}{b-a}\sum_{k=0}^{K-1}\bigl\|\mathbf p(s_{k+1})-\mathbf p(s_k)\bigr\|_2,
\end{split}
\label{eq:camera}
\end{equation}
where $a=s_0<s_1<\dots<s_K=b$ are the decoded times in $[a,b]$ and $h>0$ is the temporal half-window around the target time; the local speed estimate requires observation support at both $s-h$ and $s+h$. Because the poses of unread frames are unknown, average speed integrates the path only over the decoded poses; a turn between two decoded times would be cut short, so the estimate is supported only when consecutive decoded times are at most $\delta_{\mathrm{gap}}$ apart, and larger intervals become missing clues that direct further reading in $[a,b]$. Target times require decoded frames at or bracketing them; positions are never extrapolated.
Mounting orientation compares the camera forward direction with the direction of planar motion and therefore assumes that the motion follows the forward direction of the platform.

\section{Implementation Details}

\label{app:tools}

\subsection{Foundation Models}

\method{} relies on several frozen foundation models to perceive the video and to reconstruct it in metric 3D.
These models remain frozen and are called through the operations of Sec.~\ref{sec:method}.
They provide the coordinates used for geometric computation.
The category size range is a separately recorded VLM prior used in fragment fusion and size diagnosis.
\begin{itemize}[leftmargin=*,itemsep=2pt,topsep=2pt]
\item \textbf{Rex-Omni}~\citep{jiang2025rexomni}. Rex-Omni is a 3B-parameter multimodal language model that formulates detection as the prediction of quantized coordinate tokens and detects arbitrary categories given as text. \method{} uses it for open-vocabulary role grounding: it returns at most eight boxes for each role name in a frame.
\item \textbf{SAM~3}~\citep{carion2025sam3}. SAM~3 segments every instance of a concept given as a noun phrase, an image exemplar, or both. \method{} uses the SAM~3.1 checkpoint and prompts it with each Rex-Omni box together with the role name, and with the role name alone when Rex-Omni returns no box, so that every observation of a role carries a pixel mask from which its points are lifted.
\item \textbf{Speed3R}~\citep{ren2026speed3r}. Speed3R is a feed-forward multi-view reconstruction model that replaces dense global attention with sparse attention, and we use its variant built on the $\pi^3$ backbone~\citep{wang2025pi3}, which predicts camera poses and local point maps without a reference view. In \method{} it predicts the local points, poses, and confidences of the whole reconstruction set in one coordinate frame, and the intrinsics are recovered from the local points.
\item \textbf{Depth Anything~3}~\citep{da32025}. Depth Anything~3 predicts depth and camera geometry from any number of views. \method{} uses the DA3NESTED-GIANT-LARGE-1.1 checkpoint only for metric scale: it predicts metric depth on at most eight anchor frames spread over the timeline of the reconstruction set, and the depth ratios between these anchors and Speed3R give one global scale that rescales the Speed3R depths and pose translations. The final depth of every frame in the reconstruction set is the scaled Speed3R depth; DA3 is not used for pose-conditioned depth refinement in this configuration.
\item \textbf{GeoCalib}~\citep{veicht2024geocalib}. GeoCalib estimates camera gravity and intrinsics from a single image by combining a network with geometric optimization. \method{} uses its up direction for every reconstructed camera and combines the estimates into one shared up vector, which defines the horizontal plane of the object boxes and the bearings of direction questions. After each update, the up observations of the initial cameras are reused and transformed by the current poses, with a fallback when the initial gravity is unavailable.
\item \textbf{SigLIP}~\citep{zhai2023siglip}. SigLIP is a vision--language model trained with a pairwise sigmoid loss that embeds images and text in a shared space. \method{} uses the so400m-patch14-384 checkpoint to rank frames against the text ``A photo of'' followed by a role name, both when it proposes the initial source views of each role and when it selects which decoded frames of a window to retain on object questions; camera questions do not use semantic ranking.
\end{itemize}

\subsection{Roles and Execution Settings}

\paragraph{VLM roles.}
For each experimental configuration, a frozen VLM backbone serves the grounding and decision prompts of the Perceiver through role-specific system prompts, and serves the Reasoner through the unchanged baseline request.
The backbone is specified in the corresponding result table.
\begin{itemize}[leftmargin=*,itemsep=2pt,topsep=2pt]
\item \textbf{Grounding (Prompts 1--3).} In a text-only routing stage, it reads the question, the options, and benchmark-specific instructions and produces the task specification. In a later grounding stage, it reads overview frames, crops, and candidate groups, proposes source views for each role, states the category size prior for size questions, and binds each role to the asked instance.
\item \textbf{Decision (Prompt 4).} It receives a structured card with the task, the current estimates, their missing clues, the offered inspections and windows, the remaining budget, and previous actions, together with a bird's-eye view of the current map when it can be rendered, and returns one offered action.
\item \textbf{Reasoner (Prompt 5).} It answers from the unchanged baseline request, whose images are the 32 (VSI-Bench) or 30 (STI-Bench) baseline frames, or 32 (UCS-Bench) and 64 (OVO-S-Bench) uniformly sampled frames before the query time, with the text of the measurements released by the Evidence Gate appended.
\end{itemize}

\paragraph{Execution.}
Frames are decoded with PyAV at requested timestamps, and every frame keeps its timestamp and content hash.
On VSI-Bench, the overview consists of the $N_0=32$ baseline frames, and the initial reconstruction set holds at most 16 frames: two source views per role and up to eight in total, then the frames farthest in time from those already chosen. On STI-Bench, camera questions initialize the reconstruction set with at most 16 frames at and around the target times, object questions follow the VSI-Bench rule, and frames decoded outside the 30 baseline frames count against the decoding budget.
On object questions, a seek decodes at most six unread timestamps in its window, each at the middle of the largest unread interval, and retains at most six of them; a frame is skipped as a near-duplicate when its SigLIP embedding has a cosine similarity above 0.985 with a retained frame less than 1\,s away.
Each map update adds at most six frames and reruns the reconstruction on the whole reconstruction set at a processing resolution of 448 pixels.

\paragraph{Deployment.}
The VLM is served with vLLM on two NVIDIA RTX A6000 GPUs (48\,GB), one replica per GPU, and each question is routed to one replica for all three roles.
The foundation models run as separate HTTP services on two further RTX A6000 GPUs, so detection, segmentation, reconstruction, and retrieval requests from concurrent questions are served independently of the VLM.

\paragraph{Budgets.}
The Reasoner always receives the 32 (VSI-Bench) or 30 (STI-Bench) baseline frames, or 32 (UCS-Bench) and 64 (OVO-S-Bench) uniformly sampled frames before the query time, independently of the acquisition budgets.
Acquisition allows at most five seeks, at most five map updates after the initial map (an inspection may also consume one), at most six frames per update with a reconstruction set of at most 46 frames, at most 30 newly decoded frames, and at most 30 retained frames.
Every newly decoded frame, including discarded ones, is charged to the decoding budget, and every retained frame to the retention budget; the initial reconstruction set does not count as a seek.
The Perceiver makes at most eight decisions per map version, and the count is reset after a successful map update.
Three acquisition actions directed at a role that remains unmapped end the search for it.
For camera quantities, main and subset reconstructions share a budget of 12, of which at most six are subset reconstructions.
The soft limit of 420 seconds is checked between steps, so tool calls in progress and the final Reasoner call can exceed it.

\section{Evaluation Benchmark Details}

\label{app:benchmarks}

We evaluate \method{} on four video spatial reasoning benchmarks.
This section describes each benchmark and the subcategories that correspond to the columns of the main results tables.

\paragraph{VSI-Bench.}
VSI-Bench~\citep{yang2025vsi} contains 5,130 questions on indoor scan videos.
Numerical answers are scored by mean relative accuracy and multiple-choice answers by accuracy.
It is organized into eight tasks:
\begin{itemize}[leftmargin=*,itemsep=1pt,topsep=2pt]
\item \textbf{Obj.\ count (Object Counting).} The number of instances of a category in the room.
\item \textbf{Abs.\ dist.\ (Absolute Distance).} The metric distance between two objects, measured between their closest points.
\item \textbf{Obj.\ size (Object Size).} The length of the longest dimension of an object.
\item \textbf{Room size (Room Size).} The floor area of the room.
\item \textbf{Rel.\ dist.\ (Relative Distance).} Which candidate object is closest to a reference object.
\item \textbf{Rel.\ dir.\ (Relative Direction).} The direction of a target for a viewer who stands at one object and faces another, at three difficulty levels.
\item \textbf{Route (Route Planning).} The sequence of actions that leads from a start position to a goal.
\item \textbf{Order (Appearance Order).} The order in which objects first appear in the video.
\end{itemize}

\paragraph{STI-Bench.} STI-Bench~\citep{li2025stibench} contains 2,064 multiple-choice questions on desktop, indoor, and outdoor videos that require precise spatial-temporal understanding, scored by accuracy. The main table reports its overall accuracy. Its eight tasks fall into two groups:
\begin{itemize}[leftmargin=*,itemsep=1pt,topsep=2pt]
\item \textbf{Static Understanding.} Dimensional measurement, spatial relation, and 3D video grounding.
\item \textbf{Dynamic Understanding.} Displacement and path length, speed and acceleration, ego orientation, trajectory description, and pose estimation.
\end{itemize}

\paragraph{UCS-Bench.}
UCS-Bench~\citep{wang2026ucs} contains 8,114 timestamped questions over 532 egocentric videos, and each question may use only the stream before its query time.
Distance and reachability questions are binary, and the other questions have five options.
It is organized into four categories:
\begin{itemize}[leftmargin=*,itemsep=1pt,topsep=2pt]
\item \textbf{Traj.\ (Trajectory \& Movement).} How the user or objects move over time, including paths, intermediate landmarks, and start and end locations. Subtasks: My Trajectory and Object Trajectory.
\item \textbf{Pos.\ (Position \& Orientation).} User--object relative positions and facing directions from the user's viewpoint. Subtasks: Ego-centric Position and Relative Position \& Orientation.
\item \textbf{Prox.\ (Proximity \& Reachability).} Distance and practical reachability from the user's current or specified viewpoint. Subtasks: Distance Comparison and Reachability Judgment.
\item \textbf{Cat.\ (Category \& Quantity).} Item existence, categories, and counts as objects are moved, added, or removed. Subtasks: Object Category Recall and Quantity Change Tracking.
\end{itemize}
The overall score (Avg.) follows the official protocol of the benchmark and is not the arithmetic mean of the four category scores.

\paragraph{OVO-S-Bench.}
OVO-S-Bench~\citep{li2026ovos} contains 1,680 multiple-choice questions over 348 source videos from nine datasets, organized into 30 task types across four levels.
The four levels are:
\begin{itemize}[leftmargin=*,itemsep=1pt,topsep=2pt]
\item \textbf{L1 (Instantaneous Egocentric Perception).} The spatial structure currently in view: metric perception, local spatial relations, and dynamic spatial perception.
\item \textbf{L2 (Spatiotemporal Context Tracking).} Evidence that appeared in the prefix but is no longer visible: scene revisits, out-of-view memory, and chronological order.
\item \textbf{L3 (Generative Spatial Reasoning).} Operating on spatial structure rather than retrieving an observation: spatial simulation, consistency verification, and route planning.
\item \textbf{L4 (Allocentric Spatial Mapping).} Integrating the egocentric stream into an allocentric representation: global direction, topology, and trajectory--map alignment.
\end{itemize}
The overall score (Avg.) follows the official aggregation protocol of the benchmark.

\section{Additional Ablations}
\label{app:ablations}

\subsection{Pipeline Component Settings}
\label{app:components}

Table~\ref{tab:components} groups the implementation into five switches, which define interventions rather than modules. Geometric Measurement (GM) includes role grounding, reconstruction, object measurement, mask cleanup, fragment consolidation, and view admission. Their backends and thresholds are held fixed whenever GM is enabled; the Evidence Gate (EG) controls final value handoff separately. The all-off row answers directly from the initial 32 frames, and the GM-only row uses tools on those initial observations without acquiring further frames. With Active Acquisition (AA) enabled, the agent may inspect source views and acquire additional evidence within the common budgets. Without Map Guidance (MG), windows follow semantic cues or the timestamps of source views; with MG, the map projects the objects with missing clues into known cameras to propose windows. Without Map Feedback (MF), reconstruction, detection, and binding of new observations are deferred to a terminal update, so the acquisition policy relies on the initial geometric estimates, diagnostics, bindings, and renderings. Reconstruction uses common trigger rules and budget caps, and every geometric variant uses the same terminal readout rule. Without EG, the Reasoner receives every available value within the capability of each operator, including its limitations; with it, the EG rules apply. In every row, the Reasoner's images are the 32 baseline frames. The final two rows can therefore reuse the same acquired evidence and differ only in Reasoner handoff, as in the All and EG replays of Table~\ref{tab:reader}. The component table measures conditional increments; Table~\ref{tab:core} separately crosses MG and MF with EG fixed on.

\subsection{Acquisition Window Variants}
\label{app:windows}

Fig.~\ref{fig:windows} changes only where the search windows are placed. Frame reading (at most six unread timestamps at the midpoints of the largest unread intervals), SigLIP retention, deduplication, map feedback, the Evidence Gate, and all budgets follow the full agent.
\textbf{Map-anchored} windows are centered on the reconstructed camera selected by the anchor ranking of Appendix~\ref{app:diagnosis} and bounded by the midpoints to its temporal neighbors in the reconstruction set, as in Eq.~(\ref{eq:window}).
\textbf{Semantic} windows are centered on a frame in which the role has already been grounded and bounded by the midpoints to the neighboring overview frames.
\textbf{Whole range} uses the entire accessible temporal range.
\textbf{Random} keeps the length of the map-anchored window offered for the same missing clue and places it uniformly at random within the accessible range, respecting clip and query-time boundaries.
In every variant, a role that has not been located in any frame may additionally be searched over the whole accessible range.

\subsection{Reasoner Context}
\label{app:reasoner}
Table~\ref{tab:reader} fixes the trajectory of the full agent and changes only what the Reasoner receives besides the 32 baseline frames.
Releasing only gated values gives 73.9, 0.8 points above releasing every value (73.1).
Showing the acquired frames instead barely helps (70.7), and adding them to the gated values even lowers the score to 73.4, consistent with Uniform-64 falling below Uniform-32.
The Reasoner does not reliably integrate geometry across additional views on its own; the benefit of acquisition lies in turning new views into checked measurements.

\begin{table}[!htb]
\centering
\footnotesize
\caption{\textbf{Ablation study on Reasoner context.} The frames read are fixed; only the Reasoner's extra input changes. All: every available measurement; EG: gated measurements only.}
\label{tab:reader}
\vspace{-4pt}
\setlength{\tabcolsep}{5pt}
\begin{tabular}{lcc}
\toprule
Measurement text & Baseline frames & + Acquired frames \\
\midrule
None & 70.0 & 70.7 \\
All & 73.1 & 72.6 \\
EG (ours) & \cellcolor{tablegroup}\textbf{73.9} & 73.4 \\
\bottomrule
\end{tabular}
\end{table}

\section{Prompts Used in \method{}}
\label{app:prompts}

We list the prompts of the frozen VLM in the order in which they are called for a question; the decision prompt is called once per decision. Prompts 1--4 serve the Perceiver, and Prompt 5 serves the Reasoner. Text in angle brackets is filled in at run time, and the measurement-convention slot of Prompt~1 follows the question format of each benchmark (Sec.~\ref{sec:init}). Figs.~\ref{fig:prompt1}--\ref{fig:prompt5} list them in this order.

\section{Qualitative Case Studies}
\label{app:cases}

\begin{figure*}[p]
\centering
\includegraphics[width=\linewidth,height=0.88\textheight,keepaspectratio]{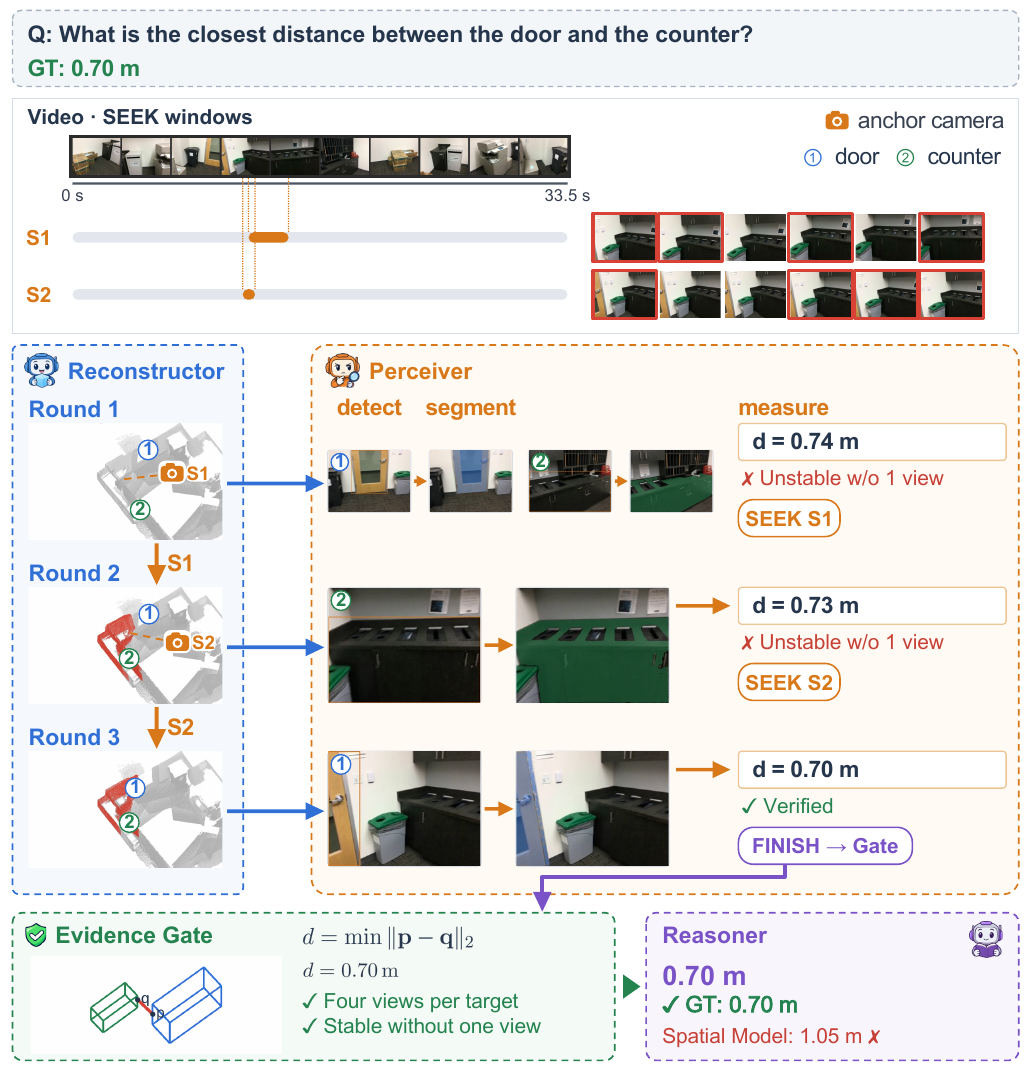}
\caption{\textbf{Case Study \#1.} Distance between two objects.}
\label{fig:case1}
\end{figure*}

\begin{figure*}[p]
\centering
\includegraphics[width=\linewidth,height=0.88\textheight,keepaspectratio]{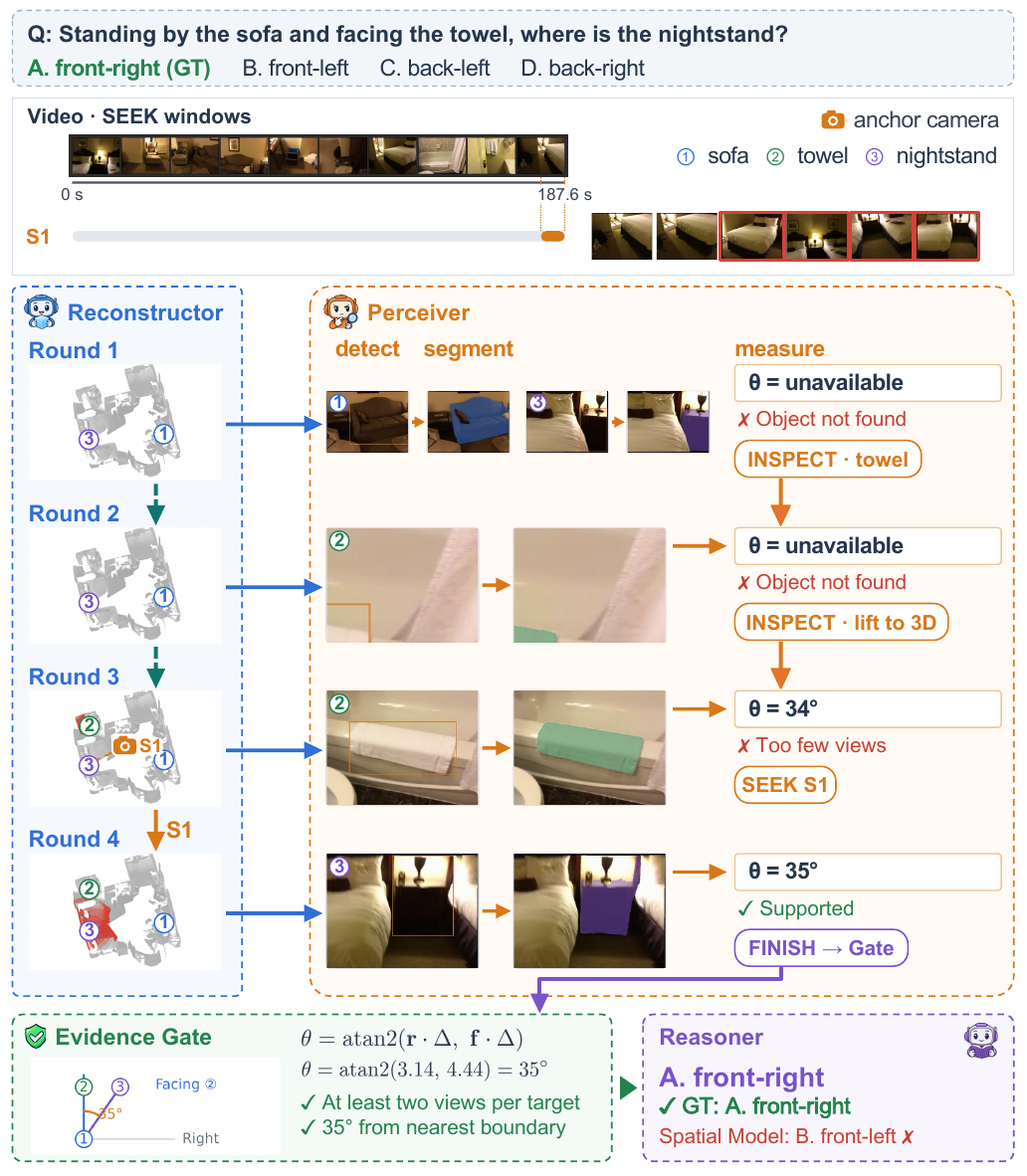}
\caption{\textbf{Case Study \#2.} Relative direction.}
\label{fig:case2}
\end{figure*}

\begin{figure*}[p]
\centering
\includegraphics[width=\linewidth,height=0.88\textheight,keepaspectratio]{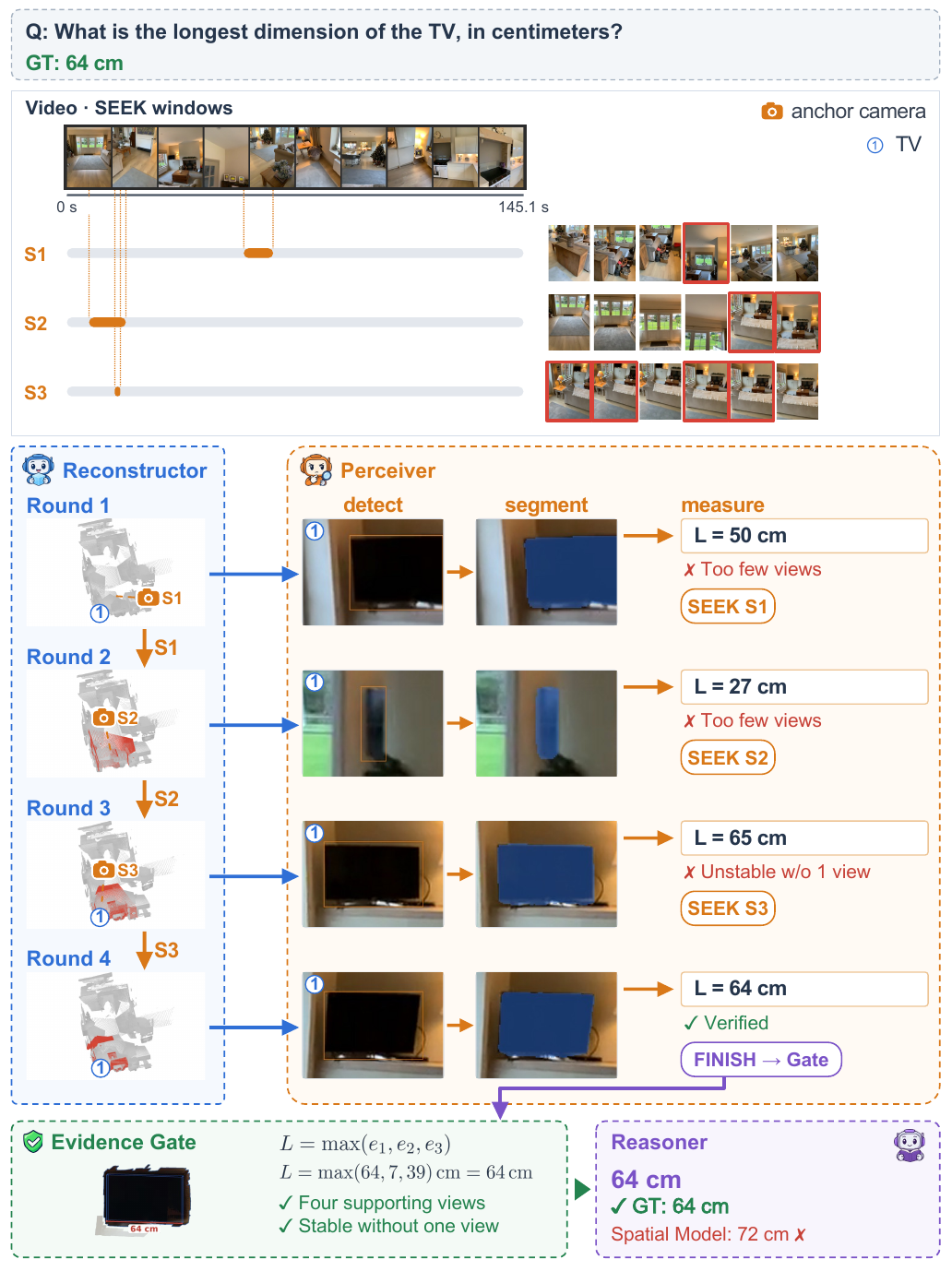}
\caption{\textbf{Case Study \#3.} Object size.}
\label{fig:case3}
\end{figure*}

We provide five qualitative case studies on how \method{} tackles spatial reasoning queries. These cases include distance between two objects (Fig.~\ref{fig:case1}), relative direction (Fig.~\ref{fig:case2}), object size (Fig.~\ref{fig:case3}), room size (Fig.~\ref{fig:case4}), and route planning (Fig.~\ref{fig:case5}).

\clearpage

\makeatletter
\renewcommand\dblfloatpagefraction{.2}
\renewcommand\dbltopfraction{.95}
\setcounter{dbltopnumber}{3}
\setlength\@dblfptop{0pt}
\setlength\@dblfpsep{14pt}
\setlength\@dblfpbot{0pt plus 1fil}
\makeatother

\begin{figure*}[p]
\begin{promptbox}{Prompt 1: Task Specification}
\psec{CORE MISSION}

Describe the measurement task, not its answer. You are a text semantic parser: use only the question and choices supplied as data. No image, object position, measurement value, or correct answer is needed.

\psec{INPUT}

\{"question": \ph{question}, "choices": \ph{answer choices}\}

\psec{RULES}

- Identify the subject of the question first: a named person or object is NOT the recording camera.

- Do not choose a choice or predict a value. Choices are candidates, not answers; copy each choice into the option mapping.

- Extract named objects from the QUESTION, even if absent from choices. A role name is a physical object noun phrase: keep identifying modifiers; omit articles, plural notation, and explanatory prose. A role must not be the viewer (e.g., "I" in "If I am standing by ..."), a pronoun, an axis, or a person performing an action.

- Copy target times only from the question text; never extract timestamps or measurement values from choices. Report an explicitly requested unit faithfully; otherwise use the canonical unit.

- "certain" means the requested task is clear, NOT that you know its answer. Set quantity to "other" and certain to false only if the TEXT omits a required object or the requested measurement is ambiguous or unsupported.

\ph{measurement conventions: measurable quantities, the roles each requires, and canonical units}

\psec{OUTPUT FORMAT}

One JSON object with the task contract: quantity, certain, unit, roles, reference, target times, option mapping, and a short reason.
\end{promptbox}
\caption{\textbf{Prompt for task specification (Prompt~1).}}\label{fig:prompt1}
\end{figure*}

\begin{figure*}[p]
\begin{promptbox}{Prompt 2: Role Localization}
\psec{CORE MISSION}

You locate the objects named by a spatial question in video frames.

\psec{INPUT}

Question: \ph{question}\quad Options: \ph{options}

\ph{overview frames, each preceded by its F ID and timestamp}

Task contract: \ph{task contract from Prompt 1}

\psec{RULES}

- Each image is preceded by its F ID and timestamp. The task contract lists every object role. Comparison options are separate objects to locate, not answers.

- For each role, list up to two F IDs where that object is clearly visible; use [] when you cannot find it.

- Write at most one short observation about what the frames show for this question, and up to three gaps: evidence another view could provide, such as an occluded end or an object not seen yet. Attach each gap to one role.

- Do not answer the question and do not estimate distances, sizes, directions, counts or orders.

\psec{OUTPUT FORMAT}

JSON only: \{"role\_sources": \{\ph{role}: [\ph{F IDs}]\}, "observations": [...], "gaps": [...]\}

\psec{VARIANTS}

Without named roles: name up to four physical objects or places the answer depends on, as short detector phrases, with up to two F IDs each; do not answer the question.

Size prior: "Give the typical range of the \ph{dimension} dimension of this object category in indoor scenes, in centimeters. This is a category prior, not a measurement of this video." Output: \{"low\_cm", "high\_cm"\}.
\end{promptbox}
\caption{\textbf{Prompt for role localization (Prompt~2).}}\label{fig:prompt2}
\end{figure*}

\begin{figure*}[p]
\begin{promptbox}{Prompt 3: Role Binding}
\psec{CORE MISSION}

Select the physical object requested by requested\_role from the object-group cards.

\psec{INPUT}

Question: \ph{question}\quad Options: \ph{options}

\{"task": \ph{quantity}, "requested\_role": \ph{role}, "other\_roles": \ph{other roles}\}

\ph{up to four context frames}\quad \ph{object-group cards with O/F-labelled source crops}

\psec{RULES}

- Each card shows real source crops labelled O ID / F ID; yellow outlines mark candidate boxes, not mask contours. Full frames give context.

- A group proposes that its members show one object, from estimated 3D overlap and detector category; a group or a detector label is a proposal, not identity truth.

- Select one group, or several groups only when they visibly show parts of the same physical object, with only the member O IDs that visibly show it, at most 4 O IDs per frame. Exclude wrong or unidentifiable members. [] means unresolved.

- Partial views are useful when identifiable. Other roles are context.

- Do not answer the question or write numbers.

\psec{OUTPUT FORMAT}

\{"selection": [\{"group\_id", "member\_ids"\}], "observations": [\ph{visible support: occlusion, truncation at the image border, reflection}], "gaps": [\ph{at most one remaining visual gap}]\}

\psec{VARIANT}

When every instance of a category is needed: verify every visible instance using the original frames and the cards; several distinct objects in one frame are valid; reject wrong detections and reflections; return the accepted O IDs without giving a count, an order or an answer.
\end{promptbox}
\caption{\textbf{Prompt for role binding (Prompt~3).}}\label{fig:prompt3}
\end{figure*}

\begin{figure*}[p]
\begin{promptbox}{Prompt 4: Decision}
\psec{CORE MISSION}

You choose the next evidence-gathering step for a spatial question about a video. A partial 3D map is built only from the frames read so far.

\psec{INPUT: DECISION CARD}

Question: \ph{question}\quad Options: \ph{options}

Task: \ph{task contract}

Map v\ph{k}: \ph{n} reconstructed frames; \ph{m} frames read.

- \ph{role}: \ph{accepted masks and their frames}; \ph{views in the map} (or: not located)

Estimate \ph{operator} \ph{roles} = \ph{value} (passes the support checks | withheld: \ph{reason})

Recent actions: \ph{previous actions and their outcomes}

Deficits: \ph{deficit id} [\ph{kind}] \ph{description}

Offered actions:

\quad I\ph{j} inspect \ph{frame IDs} for \ph{roles}: \ph{purpose}

\quad W\ph{j} seek \ph{start}-\ph{end}s for \ph{deficit}: \ph{anchor camera and intended evidence}

\quad FINISH answer with the current evidence

Budget: seeks \ph{s}, map updates \ph{u}, probes \ph{p}, decisions on this map \ph{d}, about \ph{t} s left.

\ph{text summary and bird's-eye view of the partial map}

\psec{RULES}

- The state lists the current estimate, what it still lacks (deficits), the actions that can address them, and the remaining budget.

- An inspection (I*) reuses frames already read: it adds accepted views of an object to the map, detects an object in frames ranked for it, or rechecks which masks show it. It decodes no new frame.

- A seek (W*) reads new frames inside a time window. An anchored window comes from a reconstructed camera that views the missing location from a new direction; frames recorded near that time tend to share its viewpoint.

- FINISH stops acquisition.

- Pick the action most likely to add evidence this question still needs. Finish when the deficits are resolved or the remaining actions are unlikely to help.

\psec{OUTPUT FORMAT}

\{"choice": \ph{offered action ID or FINISH}, "purpose": \ph{one short sentence}\}
\end{promptbox}
\caption{\textbf{Prompt for decision (Prompt~4).}}\label{fig:prompt4}
\vspace{4pt}
\begin{promptbox}{Prompt 5: Final Answer}
\psec{NOTE}

The Reasoner has no prompt of its own: it receives the benchmark's original request, with the released measurements appended as checkable tool estimates.

\psec{INPUT}

\ph{baseline benchmark request: baseline frames $\mathcal{U}$, question, options, and answer-format instruction}

Measurements from a 3D reconstruction of the video frames (tool estimates; check them against the images):

\ph{released measurements, one per line}

Example lines for different quantities:

Closest-point distance between the \ph{object A} and the \ph{object B}: \ph{d} m (views at \ph{times}).

The \ph{object} is first detected at \ph{t} s; it is not detected in the inspected frames at \ph{earlier times}.

Bearing of the \ph{target} for a viewer at the \ph{standing object} facing the \ph{facing object}: \ph{$\theta$}$^\circ$ (\ph{direction category}).

Longest dimension of the \ph{object}: \ph{l} cm (views at \ph{times}).

Horizontal extent of the room: \ph{A} m$^2$.

Observed instances of \ph{category}: \ph{n}; objects in unread parts of the video are not included.

Camera displacement from \ph{a} s to \ph{b} s: \ph{d} m.

\psec{OUTPUT FORMAT}

\ph{the benchmark's own answer format}

\end{promptbox}
\caption{\textbf{Prompt for final answer (Prompt~5).}}\label{fig:prompt5}
\end{figure*}

\clearpage

\begin{figure*}[p]
\centering
\includegraphics[trim=22 87 22 85,clip,width=\linewidth,height=0.88\textheight,keepaspectratio]{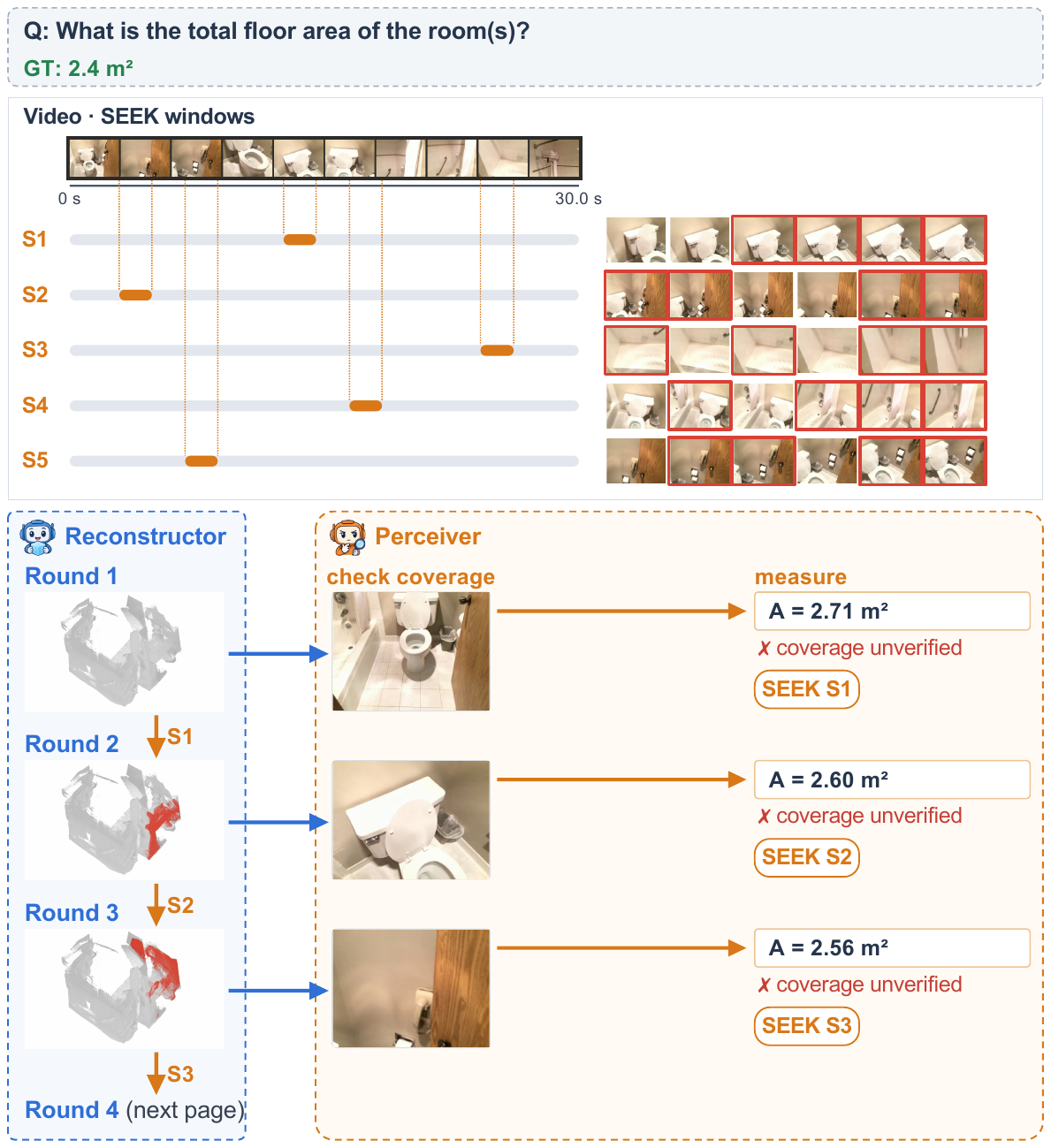}
\caption{\textbf{Case Study \#4.} Room size (Rounds~1--3; continued on the next page).}
\label{fig:case4}
\end{figure*}

\begin{figure*}[p]
\addtocounter{figure}{-1}
\centering
\includegraphics[trim=22 253 22 85,clip,width=\linewidth,height=0.88\textheight,keepaspectratio]{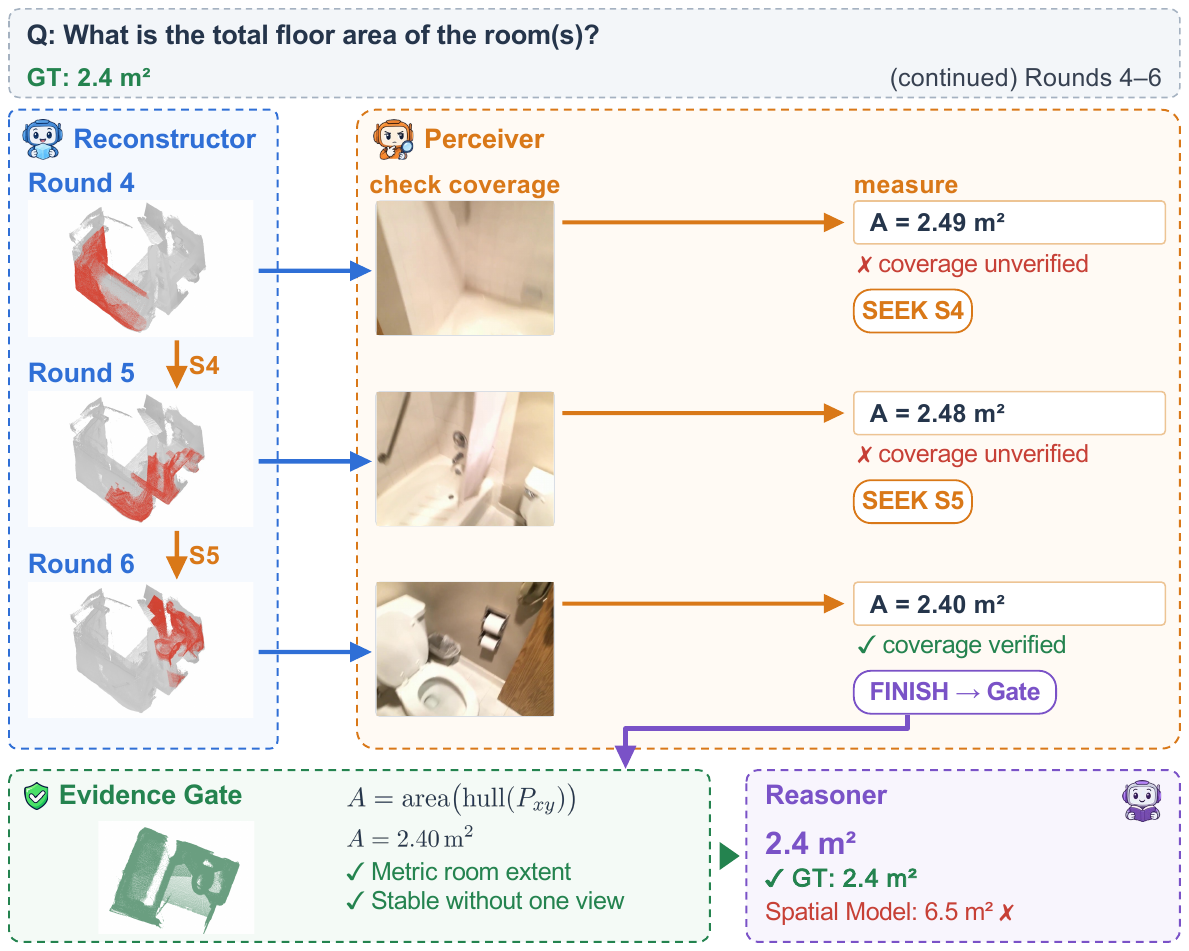}
\caption{\textbf{Case Study \#4 (continued).} Room size (Rounds~4--6).}
\end{figure*}

\begin{figure*}[p]
\centering
\includegraphics[trim=22 78 22 78,clip,width=\linewidth,height=0.88\textheight,keepaspectratio]{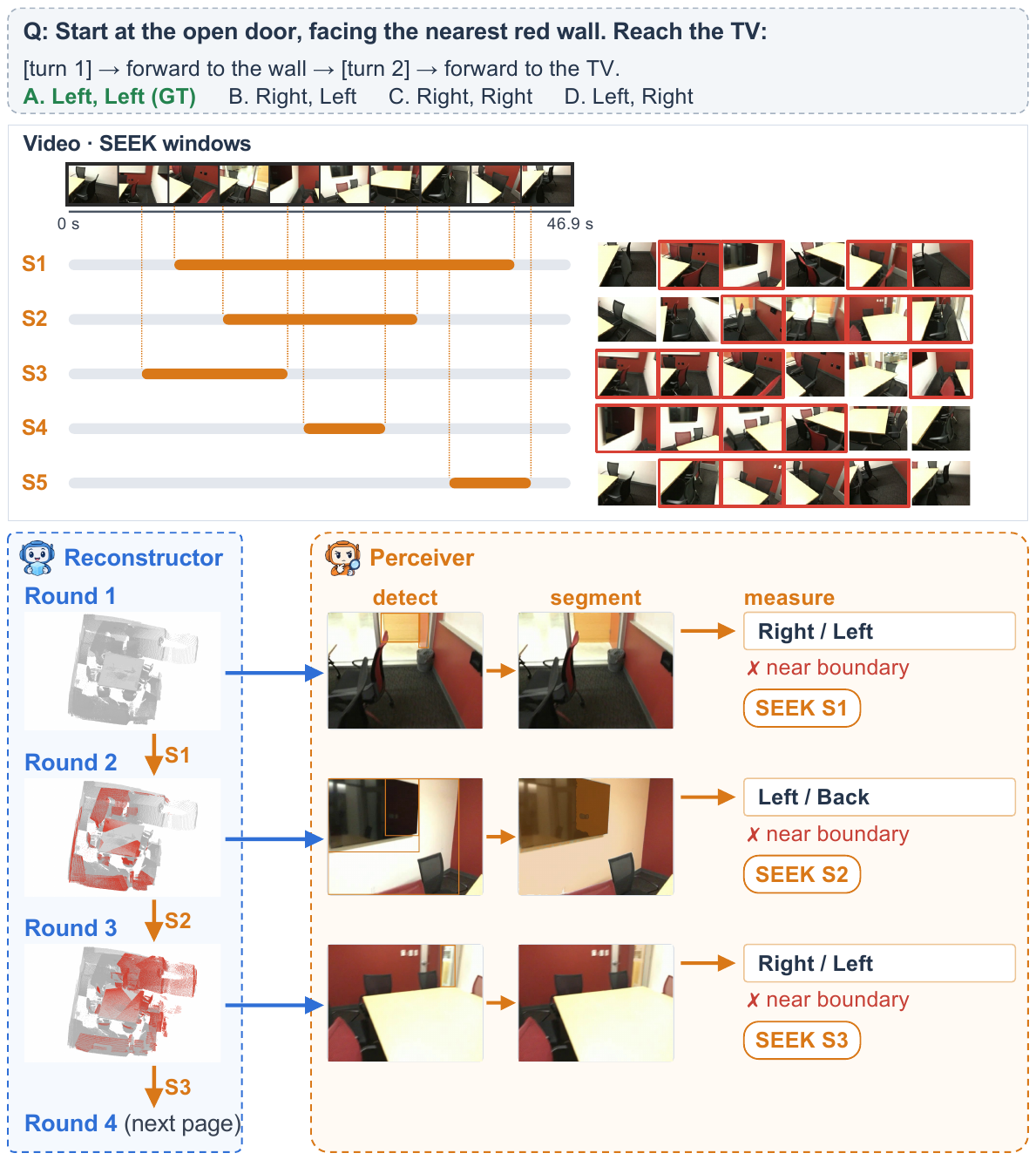}
\caption{\textbf{Case Study \#5.} Route planning (Rounds~1--3; continued on the next page).}
\label{fig:case5}
\end{figure*}

\begin{figure*}[p]
\addtocounter{figure}{-1}
\centering
\includegraphics[trim=22 245 22 78,clip,width=\linewidth,height=0.88\textheight,keepaspectratio]{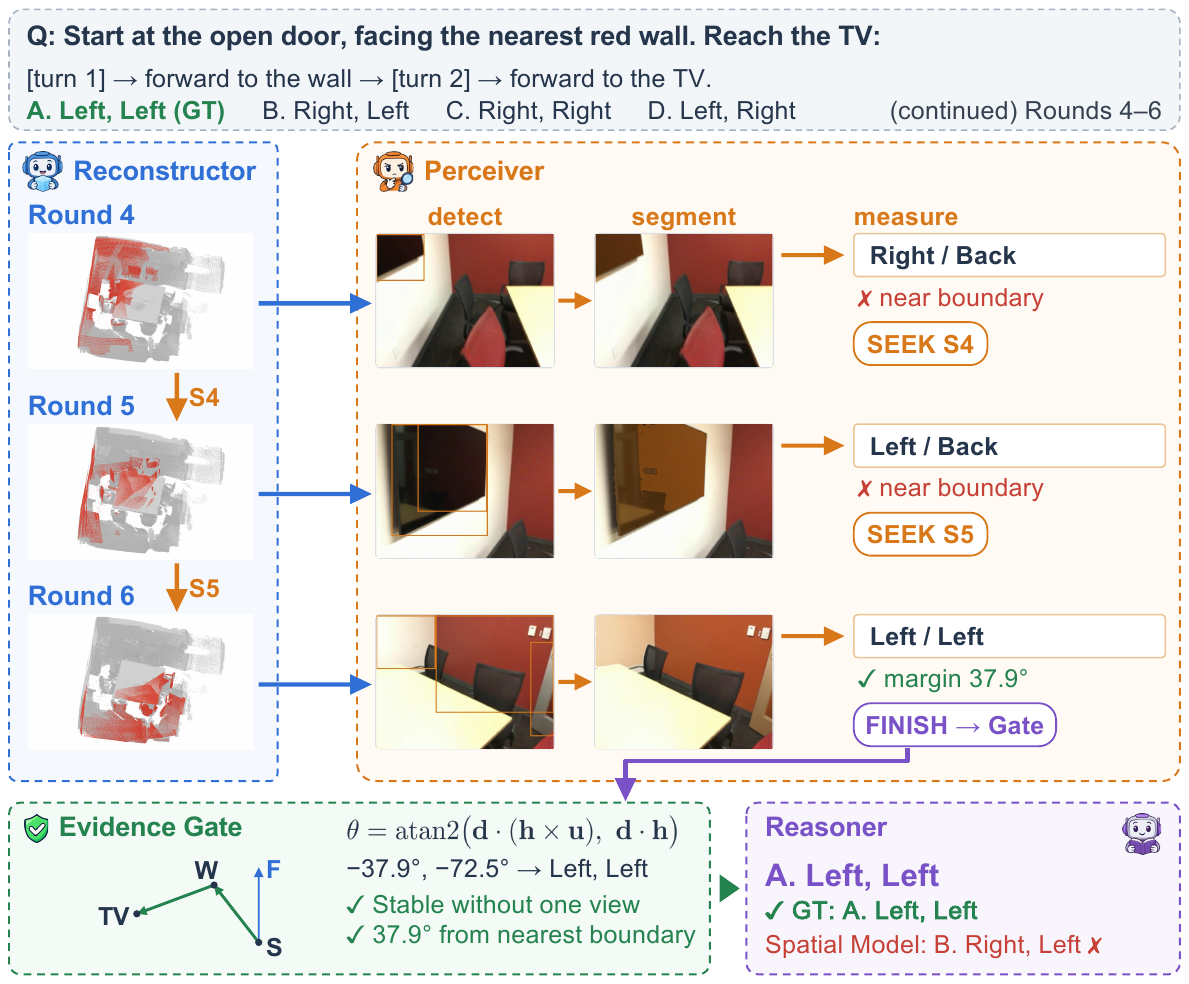}
\caption{\textbf{Case Study \#5 (continued).} Route planning (Rounds~4--6).}
\end{figure*}

\end{document}